\documentclass[10pt,twocolumn,letterpaper]{article}

\usepackage[pagenumbers]{cvpr}      

\usepackage{cuted} 

\usepackage{currfile} 

\usepackage{caption} 
\usepackage{tikz}     
\usetikzlibrary{calc}
\usepackage{caption} 

\usepackage{dsfont}
\usepackage[inline]{enumitem}
\usepackage{xcolor}
\usepackage{amsmath}
\usepackage{amsfonts}
\usepackage{amssymb}
\usepackage{array}
\usepackage{multirow}
\usepackage{color}
\usepackage{colortbl}
\usepackage{framed}
\usepackage{bm}
\usepackage{bbm}
\usepackage{xspace}
\usepackage{enumitem}
\usepackage{algorithm}
\usepackage{listings}
\usepackage{url}
\usepackage{booktabs}
\usepackage{pifont} 
\usepackage{xfrac}
\usepackage{rotating}
\usepackage{makecell}
\usepackage{stfloats}
\usepackage{amsthm}
\usepackage{tabularx}
\usepackage{caption}
\usepackage{wrapfig}
\theoremstyle{definition}
\newtheorem{definition}{Definition}[section]

\definecolor{Gray}{gray}{0.9}
\definecolor{DarkGray}{gray}{0.3}
\definecolor{LightCyan}{rgb}{0.88,0.95,1}
\definecolor{LightCyan}{rgb}{0.87, 0.94, 0.84}
\definecolor{LighterGreen}{rgb}{0.94, 0.96, 0.93}

\definecolor{blond}{rgb}{0.98, 0.94, 0.75}
\definecolor{green}{rgb}{0.0, 0.62, 0.42}
\definecolor{green_into_the_wild}{rgb}{0.0, 1.0, 0.0}
\definecolor{light_green_into_the_wild}{rgb}{0.3, 0.7, 0.3}
\definecolor{red_into_the_wild}{rgb}{1.0, 0.0, 0.0}
\definecolor{yellow_into_the_wild}{rgb}{0.7, 0.7, 0.0}
\definecolor{light_blue_into_the_wild}{rgb}{0.0, 0.5, 1.0}
\definecolor{fuchsia_into_the_wild}{rgb}{0.6, 0.0, 0.6}
\definecolor{light_fuchsia_into_the_wild}{rgb}{0.4, 0.2, 0.2}
\definecolor{lightgray}{gray}{0.93}
\definecolor{Lavender}{HTML}{E6E6FA}

\newcommand{\ours}{\textsc{DeAl}\xspace}
\newcommand{\method}{\textsc{DeAl}\xspace}

\definecolor{best}{HTML}{CC6677}
\definecolor{second}{HTML}{E8992E}
\newcommand{\best}[1]{\textcolor{best}{\textbf{#1}}}
\newcommand{\second}[1]{\textcolor{second}{\textbf{#1}}}

\usepackage{amsmath,amsfonts,bm}

\def\eqref#1{equation~\ref{#1}}

\def\1{\bm{1}}

\def\rvu{{\mathbf{i}}}

\def\rvo{{\mathbf{o}}}

\def\rvu{{\mathbf{u}}}
\def\rvv{{\mathbf{v}}}

\def\rvx{{\mathbf{x}}}
\def\rvy{{\mathbf{y}}}
\def\rvz{{\mathbf{z}}}

\def\rmP{{\mathbf{P}}}

\def\rmW{{\mathbf{W}}}
\def\rmX{{\mathbf{X}}}
\def\rmY{{\mathbf{Y}}}
\def\rmZ{{\mathbf{Z}}}

\def\vzero{{\bm{0}}}
\def\vone{{\bm{1}}}

\DeclareMathAlphabet{\mathsfit}{\encodingdefault}{\sfdefault}{m}{sl}
\SetMathAlphabet{\mathsfit}{bold}{\encodingdefault}{\sfdefault}{bx}{n}

\def\sR{{\mathbb{R}}}

\setlist{leftmargin=*}

\usepackage{acronym}
\acrodef{nn}[NN]{Neural Network}
\acrodef{ssl}[SSL]{self-supervised learning}
\acrodef{cl}[CL]{contrastive learning}
\acrodef{vlm}[VLM]{language-aligned vision model}

\definecolor{cvprblue}{rgb}{0.21,0.49,0.74}
\usepackage[pagebackref,breaklinks,colorlinks,allcolors=cvprblue]{hyperref}
\usepackage[capitalize,noabbrev]{cleveref}
\crefname{appendix}{App.}{Appendices}
\Crefname{appendix}{Appendix}{Appendices}

\usepackage{lipsum}

\def\confName{CVPR}
\def\confYear{2027}

\title{\ours: Dense Multi-Modal Alignment of Frozen Unimodal Encoders}

\author{
Krishna Sri Ipsit Mantri$^{1,2}$ \quad
Huyen Vo$^{3,4}$ \quad
Isabel Valera$^{3,4}$ \quad
Zorah L\"ahner$^{1,2}$\\
$^{1}$University of Bonn \quad
$^{2}$Lamarr Institute for Machine Learning and Artificial Intelligence\\
$^{3}$Department of Computer Science, Saarland University \quad
$^{4}$Max Planck Institute for Software Systems\\
{\tt\small \{kmantri,laehner\}@uni-bonn.de, \{vo,ivalera\}@cs.uni-saarland.de}
}

\begin{document}
\twocolumn[{%
\renewcommand\twocolumn[1][]{#1}%
\maketitle
\begin{center}
    \captionsetup{type=figure}
    \includegraphics[width=\linewidth]{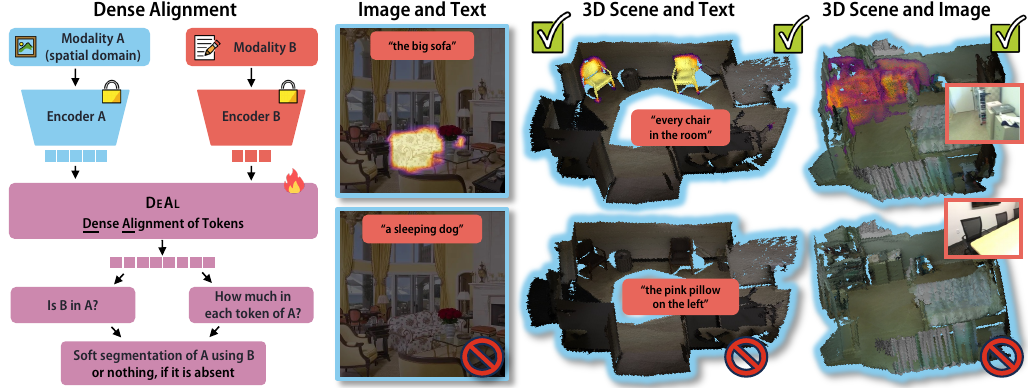}
    \captionof{figure}{\textbf{Dense alignment with \method.} \method aligns the
tokens of a spatial modality with an input of a second modality while both
encoders stay frozen. It predicts whether the second input is present and
how much of it each token contains. The same design localizes text
in images, text in 3D scenes, and images in 3D scenes. \method predicts an empty map when the query is absent from the input.}
    \label{fig:teaser}
\end{center}%
}]

\begin{abstract}

Self-supervised learning on spatial modalities, such as images and 3D point clouds, produces token features that capture rich spatial structure. However, existing cross-modal alignment methods typically operate on whole inputs, discarding fine-grained spatial information. We propose \method, a framework for {dense cross-modal alignment} that preserves spatial structure while keeping pretrained encoders frozen.
\method maps tokens from both encoders into a shared space and models their interactions with a transformer, explicitly accounting for the absence of semantic overlap. Trained with dense soft-segmentation supervision, it predicts the degree of overlap between each spatial token and the content described by the other modality.
We evaluate \method across image, text, and 3D encoders on segmentation, 3D localization, and dense feature quality. Across eight benchmarks, \method improves average mIoU from 49.5 to 54.6 over the strongest prior method , while retaining DINOv3's neighborhood purity. 
Thus, \method allows for dense cross-modal alignment and improves localization while preserving spatial structure. Our project page is available at \url{ipsitmantri.github.io/deal}.

\end{abstract}

\section{Introduction}
\label{sec:intro}

\Ac{ssl} on spatial modalities, such as images~\citep{oquab2024dinov,siméoni2025dinov3} and 3D point clouds~\citep{wu2025sonata}, produces token representations that capture rich spatial structure without labels. These representations transfer effectively to dense tasks, including segmentation~\citep{caron2021emerging,hamilton2022unsupervised}, depth estimation~\citep{yang2024depth,el2024probing}, and correspondence~\citep{edstedt2024roma}, with little or no finetuning.
%
%
Existing cross-modal alignment methods typically align whole inputs, such as images and captions, through contrastive learning~\citep{radford2021learning,zhai2022lit,frosst2019analyzing,pmlr-v2-salakhutdinov07a}, leveraging large-scale multimodal datasets~\citep{schuhmann2022laion,sharma2018conceptual,changpinyo2021conceptual,thomee2016yfcc100m}. 
However, aligning modalities at the level of whole inputs overlooks differences in the information they capture, potentially losing the fine-grained spatial structure of pretrained representations.

Dense cross-modal alignment addresses this limitation but introduces new challenges: spatial annotations are scarce and costly~\citep{lee2025mosaic3d,liu2023gres}, while standard contrastive learning can incorrectly treat semantically overlapping regions as negatives~\citep{yuksekgonul2023when,park2024rococo,bleeker2024demonstrating}. To bypass these challenges, existing methods derive dense predictions from globally aligned representations~\citep{zhou2022extract,mukhoti2023open,ruthardt2026steervit}. However, they rank tokens by similarity, selecting the closest match even when none would be correct. Thus, global alignment, whether directly or adapted for dense prediction, fails to fully exploit the spatial structure captured by unimodal encoders~\citep{sparcbica24a,li2025closer,mukhoti2023open,ranasinghe2023perceptual,zhong2022regionclip}.

We address the loss of spatial information through dense cross-modal alignment of frozen pretrained encoders. Our goal is to explicitly localize the content described by one modality within another, while distinguishing semantic presence from localization to avoid spurious alignments when no matching region exists (\Cref{fig:teaser}) and without the need for expensive fine-tuning of large foundation models.
To this end, we propose \method, which projects tokens from both encoders into a shared space and models their interactions through a transformer. Trained with dense soft-segmentation supervision, \method predicts the degree of semantic overlap for each spatial token, including the absence of a match. Our framework supports both spatial and non-spatial modalities, enabling text-guided segmentation of images and 3D point clouds, as well as image localization in 3D scenes.
Our \textbf{contributions} are:

\begin{itemize}
\item We introduce \method, a dense cross-modal alignment framework that jointly models token interactions and explicitly separates semantic presence from localization through soft-segmentation supervision.

\item We show that dense alignment can preserve spatial structure, thus improving performance: \method improves average mIoU from 49.5 to 54.6 across eight benchmarks, while maintaining neighborhood purity of DINOv3.

\item We demonstrate the versatility of \method across ten combinations of frozen image, text, and 3D encoders, spanning open-vocabulary segmentation, image localization in 3D scenes, and semantic correspondence.
\end{itemize}

\section{Related Work}
\label{sec:related}

\noindent 
\textbf{Generalizable representations.} 
Many image \ac{ssl} methods optimize a \emph{global image} embedding via  \ac{cl}~\citep{chen2020simple, he2020momentum} or negative-free self-distillation from a momentum teacher~\citep{grill2020bootstrap, caron2021emerging}.
Others learn at the \emph{local patch} level via masked image modeling~\citep{he2022masked} or joint-embedding predictive architectures~\citep{assran2023self}.

DINOv2 and DINOv3~\citep{oquab2024dinov, siméoni2025dinov3} scale iBOT~\citep{zhou2022image}, which combines both levels, on curated data, yielding \emph{all-purpose features} that transfer to dense tasks without fine-tuning the encoder.
%
These features outperform those of text-aligned encoders~\citep{radford2021learning, zhai2023sigmoid, tschannen2025siglip}, whose objective emphasizes image-level semantics over spatial detail.

In 3D, Sonata~\citep{wu2025sonata} applies the same self-distillation recipe to a point transformer~\citep{wu2024ptv3}, whose features likewise transfer to dense tasks with a frozen encoder.  Volt~\citep{yilmaz2026volt} replaces this specialized backbone with a vanilla Transformer, and Concerto~\citep{zhang2025concerto} additionally trains the point encoder to predict the features of a frozen image encoder.
Self-supervised encoders thus provide spatially structured tokens for images and point clouds, but each encoder produces them in its own feature space, aligned neither with text nor with encoders of other modalities.

\begin{figure}[t]
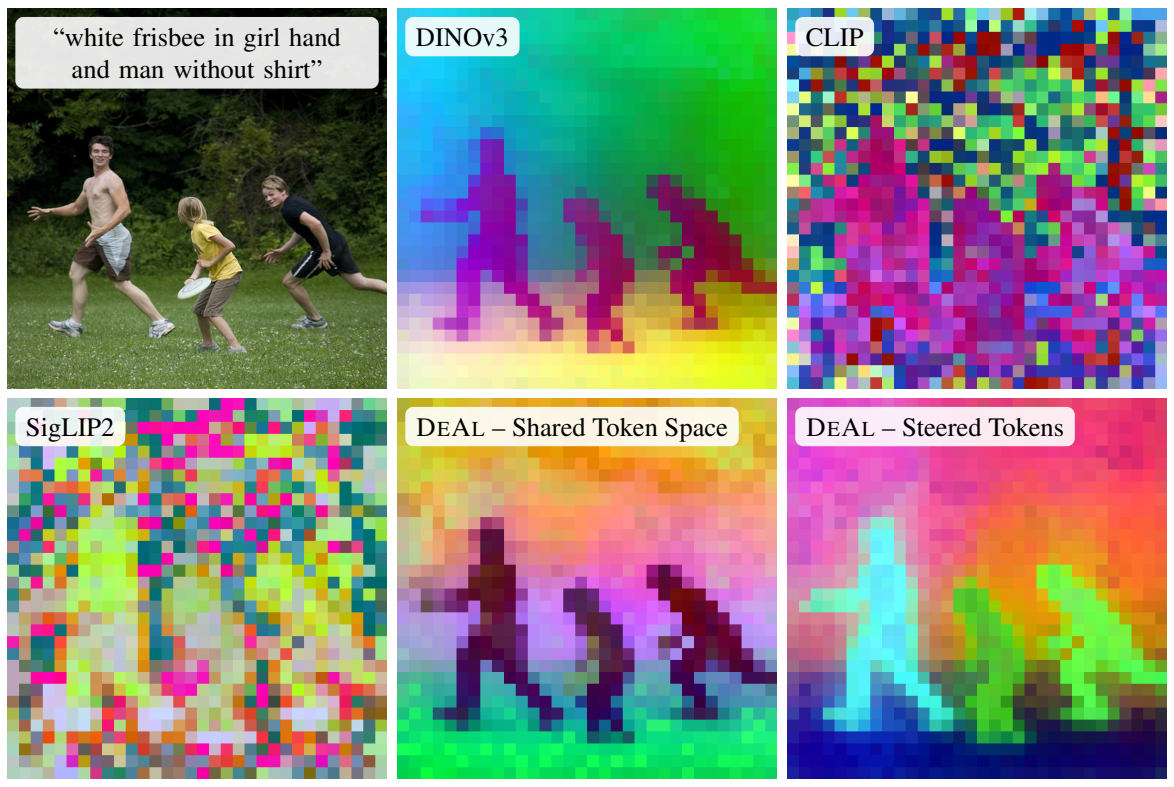

  \centering
  \begin{tikzpicture}[
      tile/.style={inner sep=0pt, outer sep=0pt, anchor=north west},
      tag/.style={anchor=north west, font=\tiny,
                  inner xsep=2pt, inner ysep=2pt, outer sep=1.5pt, align=center,
                  text height=3.4pt, text depth=0pt,
                  fill=white, fill opacity=0.9, text opacity=1, rounded corners=1.5pt},
      query/.style={anchor=north west, font=\tiny,
                  inner xsep=2pt, inner ysep=2pt, outer sep=1.5pt, align=center,
                  fill=white, fill opacity=0.9, text opacity=1, rounded corners=1.5pt}]
    \def\gap{2pt}
    \def\figscale{0.92}
    \pgfmathsetlengthmacro{\wA}{(\figscale*\columnwidth - 2*\gap)/3} 
    \pgfmathsetlengthmacro{\wT}{\wA - 7pt}                 

    \foreach \file/\name [count=\i from 0] in {
        input/, panel_0_frozen_backbone/DINOv3,
        panel_1_clip_clip_vit_large_patch14/CLIP} {
      \node[tile] (a\i) at ({\i*(\wA+\gap)}, 0)
        {\includegraphics[width=\wA]{fig/pca_panels/\file.pdf}};
      \ifnum\i>0 \node[tag] at (a\i.north west) {\name}; \fi
    }
    \node[query, text width=\wT] at (a0.north west)
      {``white frisbee in girl hand and man without shirt''};

    \foreach \file/\name [count=\i from 0] in {
        panel_2_siglip2_siglip2_so400m_patch14_384/SigLIP2,
        panel_4_stage_1_projection/\method{} -- Shared Token Space,
        panel_3_fusion_local_supervision/\method{} -- Steered Tokens} {
      \node[tile] (b\i) at ([xshift={\i*(\wA+\gap)}, yshift=-\gap]a0.south west)
        {\includegraphics[width=\wA]{fig/pca_panels/\file.pdf}};
      \node[tag] at (b\i.north west) {\name};
    }
  \end{tikzpicture}
\caption{\textbf{PCA of patch features as RGB.} CLIP and SigLIP2 show
little object structure. DINOv3 and the shared token space of \method
separate the people from the background but give all three the same
color. The steered tokens separate the man without a shirt from the
other two people, as the text query (top left) specifies.}
  \label{fig:token_pca}
  \vspace{-0.2in}
\end{figure}

\vspace{0.05in}
\noindent 
\textbf{Multimodal alignment.}

\Acp{vlm} such as CLIP~\citep{radford2021learning}, ALIGN~\citep{jia2021scaling}, and SigLIP~\citep{zhai2023sigmoid} contrastively train image and text encoders on web-scale image-text pairs.
Region- and patch-level variants~\citep{zhong2022regionclip,sparcbica24a,mukhoti2023open} improve fine-grained understanding but still derive their supervision from captions, which do not state which tokens a phrase refers to and thus admit shortcuts~\citep{yuksekgonul2023when,bleeker2024demonstrating,park2024rococo}. 

A second line of work reuses pretrained unimodal encoders: LiT~\cite{zhai2022lit} trains a text encoder against a locked image encoder, ASIF~\cite{norelli2023asif} and \cite{maniparambil2024vision} relate frozen encoders without training, and SAIL~\cite{zhang2025sail} learns lightweight alignment layers between them, consistent with the observation that representations of different modalities converge with scale~\cite{huh2024platonic}.
\texttt{dino.txt}~\cite{jose2025dinov2} and Talk2DINO~\cite{barsellotti2025talking} extend this idea to DINOv2 for dense prediction.
These methods align whole inputs or map each token independently into a space shared with a global text embedding. 
\method instead keeps both encoders frozen, relates all tokens of both inputs jointly, and trains with dense rather than caption-level supervision.

\vspace{0.05in}
\noindent 
\textbf{Open-vocabulary segmentation.}
Existing methods differ mainly in how they supervise the relation between dense features and text. 
Training-free methods modify the dense features of CLIP~\citep{zhou2022extract, wang2024sclip, lan2024clearclip, hajimiri2025pay} or combine them with localized DINO features~\citep{barsellotti2024training, lan2024proxyclip}.
Caption-supervised methods align text embeddings with frozen DINO features using image-caption pairs~\citep{barsellotti2025talking, jose2025dinov2, yoon2026dinode}.
Another line of work trains on segmentation masks, typically from COCO~\cite{coco}, and fine-tunes CLIP or adds a segmentation decoder~\cite{li2022lseg, ghiasi2022openseg, xu2023san, cho2024cat}.
Most of these methods compute a per-pixel similarity map for each query, which has no notion of absence: a query is always localized somewhere, even if it does not appear in the image.
\method predicts query presence separately from localization while keeping both encoders frozen.
\vspace{0.05in}
\noindent 
\textbf{Open-vocabulary 3D scene understanding.}
OpenScene~\cite{peng2023openscene} distills 2D per-pixel features of \acp{vlm} into a 3D encoder.
PLA~\cite{Ding_2023_CVPR}, RegionPLC~\cite{yang2024regionplc}, OV3D~\cite{Jiang_2024_CVPR}, and Mosaic3D~\cite{lee2025mosaic3d} instead train 3D encoders on point-text pairs generated by 2D captioning and segmentation models.
3D visual grounding localizes one~\cite{chen2020scanrefer} or multiple~\cite{zhang2023multi3drefer} objects described by a sentence. 
These methods train task-specific 3D encoders, while \method aligns a frozen self-supervised 3D encoder~\cite{wu2025sonata} with frozen text and image encoders.

\vspace{0.05in}
\noindent 
\textbf{Referring and concept segmentation.}
Referring expression segmentation localizes the object that a phrase describes~\cite{yu2016refcoco} and typically fuses language into a fine-tuned visual encoder~\cite{yang2022lavt}. 
GRES~\cite{liu2023gres} generalizes the task to expressions that refer to multiple instances or to none, and SAM 3~\cite{carion2026sam} segments all instances of a noun phrase with a presence head that decouples recognition from localization. 
Both train or fine-tune the visual encoder on large annotated datasets. 
SteerViT~\cite{ruthardt2026steervit} keeps a ViT frozen but inserts trainable cross-attention layers into it, so the text can change the intermediate features of the encoder. 
\method adopts the factorization into presence and overlap from SAM 3 but operates only on the output tokens of frozen encoders, which lets the same design apply to many modality combinations.

\section{Problem Statement}
\label{sec:problem}

In this paper, we consider the problem of locally aligning the representations of two frozen separately pretrained encoders of two different modalities $A$ and $B$. We assume that the encoders are transformer-based models and operate on the data by decomposing it into smaller chunks called ``tokens''. We further assume that modality $A$ exhibits spatial properties, for example an image or a 3D point cloud, and for modality $B$ to have a finite vocabulary, like natural language data. Formally, let $\Phi_A$ and $\Phi_B$ be two frozen, separately pretrained encoders for modalities $A$ and $B$ respectively. Each encoder maps an input $a \in A$ and $b \in B$ to a sequence of token features, defined as
\begin{align}
    \rmX_a := \Phi_A(a) &=  [\rvx_a^1, \rvx_a^2, \cdots, \rvx_a^{L_A}] \in \sR^{L_A \times d_A} \\
    \rmY_b := \Phi_B(b) &=  [\rvy_b^1, \rvy_b^2, \cdots, \rvy_b^{L_B}] \in \sR^{L_B \times d_B}
\end{align}
where $L_A$ and $L_B$ are the number of tokens and $d_A$ and $d_B$ are feature dimensions. For example, $a$ can be an image split into patches of $16 \times 16$ pixels, where each patch is flattened and linearly projected into one token~\citep{dosovitskiy2021an}, and $b$ can be a sentence split into subword tokens~\citep{sennrich2016neural}. Throughout this paper, we use the indices $i \in \{1, \cdots, L_A\}$ and $j \in \{1, \cdots, L_B\}$ for individual tokens in $\rmX_a$ and $\rmY_b$, denoted by $\rvx_a^i$ and $\rvy_b^j$, respectively.

Prior work shows that the token features of self-supervised foundation models for spatial modalities encode rich spatial structure. The leading principal components of the patch features of DINOv3 separate objects from the background~\citep{siméoni2025dinov3}, and the point features of Sonata behave
the same way in 3D~\citep{wu2025sonata}. Models trained with global image-text
alignment, such as CLIP~\citep{radford2021learning} and
SigLIP~2~\citep{tschannen2025siglip}, lack this structure in their patch
features, as \Cref{fig:token_pca} shows. Our goal is to align each token of $a$ with
$b$ while preserving the structure of the frozen backbone, so that the aligned
tokens still describe where things are in $a$. We now define dense alignment
formally.

\begin{definition}[Dense Alignment of Representations]\label{def:alignment}
    Given a pair of encoders $\Phi_A$ and $\Phi_B$ with token representations
    $\rmX_a$ and $\rmY_b$, we define dense alignment as the output
    \begin{align}
        \rmZ_a \triangleq T(\rmX_a, \rmY_b) \in \sR^{L_A \times d}
    \end{align}
    of a function $T$ that maps every token $\rvx_a^i$ to a new representation
    $\rvz_a^i \in \sR^d$ using information from $\rmY_b$ and the spatial structure inherent to $A$.
    \end{definition}
We define dense alignment only for the tokens of $a$, because our goal is to align representations at the level of individual tokens, such as the patches
of an image, instead of at the level of whole inputs, such as an image and its
caption. 

We learn $T$ with dense supervision. Below, we first identify the properties
that $T$ should have, and then describe the data that provides dense supervision.

\subsection{Desiderata for good alignment}\label{sec:desiderata}
In this section we identify three desirable properties for a good dense alignment function $T$. 
\begin{enumerate}[label=(D\arabic*)]
\item\label{d:space} The token representations $\rmX_a$ and $\rmY_b$ must be mapped into a \textbf{shared token space} for $T$ to learn semantic relationships. 

\item\label{d:dense} $T$ should \textbf{not degrade the spatial structure} of the features of $\Phi_A$. Prior work on cross-modal alignment reports that aligning a spatial encoder with a second modality improves global recognition, but degrades token-level feature quality~\citep{qiu2025refining,zhu2026vip,mukhoti2023open}. \ac{ssl} shows the same tension between global and dense objectives~\citep{darcet2024vision,siméoni2025dinov3}. Dense alignment depends on this structure, because $T$ must localize $b$ in $a$. We therefore require that the shared token space preserves the pairwise similarities among the original tokens, and that steering toward $b$ does not destroy them. 

\item\label{d:relational} $T$ should learn the \textbf{dense} \textbf{relationships} between the individual tokens tokens $\rvx_a^i$ and $\rvy_b^j$. Specifically, each token $\rvx_a^i$ of $a$ should be steered using all the tokens $\{\rvy_b^j\}_{j=1}^{L_B}$ of $b$, as well as the remaining tokens $\{\rvx_a^k\}_{k=1, \,k\neq i}^{L_A}$ of $a$
to prevent shortcuts~\citep{bleeker2024demonstrating,park2024rococo}. For example, if two cars are present in an image, and the tokens are steered towards ``yellow car'', the alignment map should not only match the image tokens of both cars to the word ``car'', but, by relating neighboring tokens, also bind ``yellow'' to the correct instance.

\end{enumerate}

\begin{figure}[t]
    \centering
    \includegraphics[width=\linewidth]{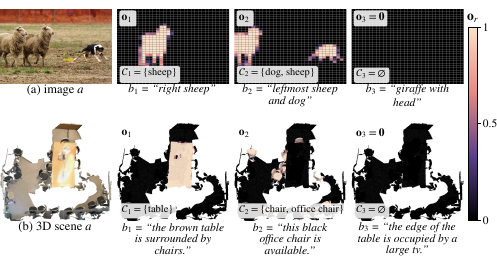}
\caption{\textbf{Training sample}
$\big(a, \{(b_r, \rvo_{r}, \mathcal{C}_{r})\}_{r=1}^R\big)$ from (a)
gRefCOCO~\citep{liu2023gres} and (b)
Multi3DRefer~\citep{zhang2023multi3drefer}. $\rvo_{r}$ gives the
fraction of each token of $a$ that belongs to the objects that $b_r$
describes, and $\mathcal{C}_{r}$ gives their classes. If $b_r$
describes no object in $a$, then $\rvo_{r} = \mathbf{0}$.}
  \label{fig:training_data}
  \vspace{-0.15in}
\end{figure}

\subsection{Training data}\label{sec:training_data}
In this paper, we use dense supervision to learn the alignment function $T$. We assume that we can extract the following information for each training sample $ \big(a,\, \{(b_r, \rvo_r, \mathcal{C}_r)\}_{r=1}^{R}\big),$ 
where for every $a \in A$ and each $b_r \in B$ describes a spatial region of $a$. The soft
segmentation map $\rvo_r \in [0, 1]^{L_A}$ gives, for each token $\rvx_a^i$,
the fraction $o_r^i$ of its pixels (or points) that fall inside the region
that $b_r$ describes. If $b_r$ describes nothing in $a$, then
$\rvo_r = \vzero$. The set $\mathcal{C}_r$ contains the classes of the objects
that $b_r$ describes, taken from a finite set of classes. The number of inputs
$R \geq 2$ can differ between samples.
\Cref{fig:training_data} shows a data sample. 
\section{\method}
\label{sec:method}

In this section, we describe the design of our method \method building on top of the notations introduced in \Cref{sec:problem}. 
Our method has one component for each of the three properties in \Cref{sec:desiderata}. 
First in \Cref{sec:dense}, we explain how we learn a shared token space for dense alignment to be meaningful \ref{d:space}, while preserving the quality of the localized features of $a$ \ref{d:dense}. Next, in \Cref{sec:steer}, we explain how our \emph{steering transformer} $F$ jointly processes the tokens $\rvx_a^i$ of $a$ and $\rvy_b^j$ of $b$ in the shared space and models dense relationships between them \ref{d:relational}.
 
\begin{figure*}[t]
  \centering
  \includegraphics[width=\textwidth]{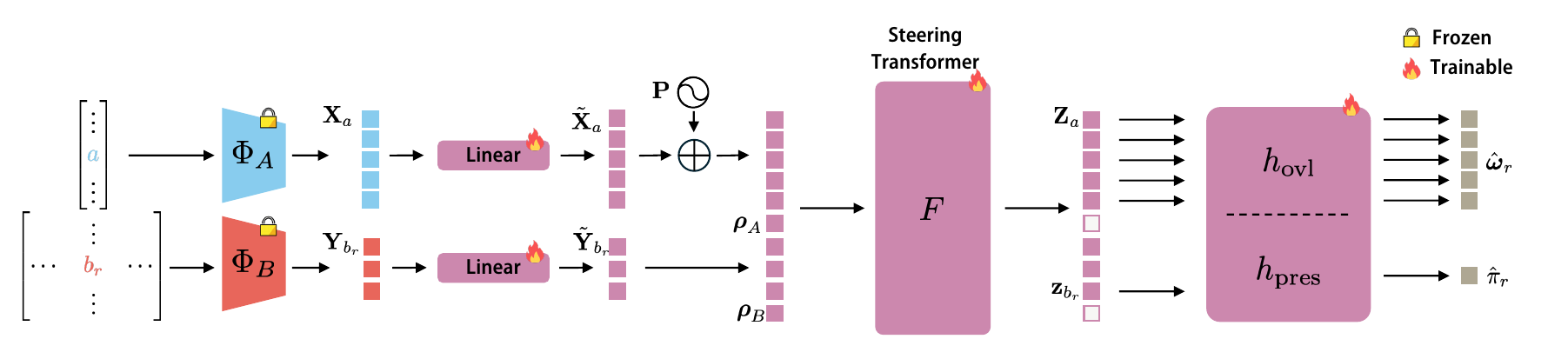}
  \caption{Overview of \method for one input $b_r$ of a training sample
$\big(a, \{(b_r, \rvo_r, \mathcal{C}_r)\}_{r=1}^{R}\big)$. We omit the batch index
$p$. The frozen encoders $\Phi_A$ and $\Phi_B$ produce the tokens $\rmX_a$ and
$\rmY_{b_r}$, which linear projections map to the shared token space as
$\tilde{\rmX}_a$ and $\tilde{\rmY}_{b_r}$ (\Cref{sec:dense}). The steering
transformer $F$ takes $\tilde{\rmX}_a + \rmP$, $\tilde{\rmY}_{b_r}$, and the
modality tokens $\boldsymbol{\rho}_A$ and $\boldsymbol{\rho}_B$, and returns
$\rmZ_a$ and the last token $\rvz_{b_r}$ (\Cref{sec:steer}). We discard the
outputs at the positions of the modality tokens (grey). From $\rmZ_a$ and
$\rvz_{b_r}$, $h_{\mathrm{ovl}}$ predicts the overlap logits
$\hat{\boldsymbol{\omega}}_r$ and $h_{\mathrm{pres}}$ predicts the presence
logit $\hat{\pi}_r$, which give the soft segmentation
$\hat{o}_r^i = \sigma(\hat{\pi}_r)\,\sigma(\hat{\omega}_r^i)$
(\Cref{sec:training}).}
  \label{fig:overview}
  \vspace{-0.1in}
\end{figure*}

Finally in \Cref{sec:training}, we show how we learn the alignment function $T$ using dense supervision data. 
\Cref{fig:overview} shows an overview of our method \method.

\subsection{Shared Token Space Learning}
\label{sec:dense}
In this section, we show how we map the tokens $\rmX_a$ and $\rmY_b$ to a shared token space \ref{d:space} before aligning them. After normalizing the token features of each modality channel-wise, we use separate linear projections to obtain $\tilde{\rmX}_a \in \sR^{L_A \times d}$ and $\tilde{\rmY}_b \in \sR^{L_B \times d}$. 

\begin{align}
    \tilde{\rmX}_a &:= \mathrm{Proj}(\rmX;\rmW_A) = \rmX_a \rmW_A^\top\\
    \tilde{\rmY}_b &:= \mathrm{Proj}(\rmY;\rmW_B) = \rmY_b \rmW_B^\top
\end{align}

\method learns these projections using a supervised contrastive loss~\citep{khosla2020supervised,pmlr-v2-salakhutdinov07a,frosst2019analyzing,miech2020end}. 
We organize a training batch as $n$ samples
$\big\{\big(a_p,\, (b_{pr}, \rvo_{pr}, \mathcal{C}_{pr})_{r=1}^{m}\big)\big\}_{p=1}^{n}$
in 
\Cref{sec:training_data}, where we sample $m$ of the $R$ inputs
of $B$ for each $a_p$. This gives an effective batch size of $nm$ triplets
$(a_p, b_{pr}, \rvo_{pr})$. To use the dense supervision, we represent the
region of $a_p$ that $b_{pr}$ describes by the average of the tokens of $a_p$
weighted by $\rvo_{pr}$, and we represent $b_{pr}$ by its last token,

\begin{align}
\label{eqn:pool}
    \rvx_{pr} = \left(\sum_{i=1}^{L_A} o_{pr}^i\, \tilde{\rvx}_{a_p}^i\right) \bigg/ \left(\sum_{i=1}^{L_A} o_{pr}^i\right), \quad
    \rvy_{pr} = \tilde{\rvy}^{L_B}_{b_{pr}},
\end{align}
and $\ell_2$-normalize both. If $b_{pr}$ is absent from $a_p$ $(\rvo_{pr} = \vzero)$, there is no region to pool, so $\rvx_{pr}$ is undefined, but $\rvy_{pr}$ remains well-defined and is used in the loss below.

\vspace{0.05in}
\noindent \textbf{Loss Terms. } 

Supervised \ac{cl}~\citep{khosla2020supervised} takes one element of the batch as an \emph{anchor} and compares it with the other elements, which we call \emph{candidates}. 
It requires a label for each anchor-candidate pair that says whether the candidate is a positive or a negative for the anchor. 
We index an anchor by $(p, r)$ and a candidate by $(q, s)$, and we label each pair $(\rvx_{pr}, \rvy_{qs})$ by the rules in \Cref{tab:labels}. 
Intuitively, a candidate is a positive if it describes the same region of $a_p$ as the anchor, or if it is the same input of $B$ as the anchor, present in another input of $A$. 
A candidate is a negative if it
describes objects of different classes, or if it is absent from $a_p$. 

We
leave all other pairs unlabeled, because their relationship is unclear. 
For
example, two descriptions of objects of the same class may or may not refer
to the same object.

Let $\mathcal{P}_{pr}$ and $\mathcal{N}_{pr}$ denote the sets of positive and
negative candidates of the anchor $\rvx_{pr}$. The supervised contrastive loss
of this anchor is
\begin{align}
    \ell_{\mathrm{NCE}}(\rvx_{pr}) = -\log
    \frac{\sum_{\rvy_{qs} \in \mathcal{P}_{pr}} \exp(\rvx_{pr}^\top \rvy_{qs} / \tau)}
    {\sum_{\rvy_{qs} \in \mathcal{P}_{pr} \cup \mathcal{N}_{pr}} \exp(\rvx_{pr}^\top \rvy_{qs} / \tau)},
    \label{eq:nce}
\end{align}
where $\tau$ is the temperature. 
For an anchor $\rvy_{qs}$ with
${\rvo_{qs} \neq \vzero}$, we define ${\ell_{\mathrm{NCE}}(\rvy_{qs})}$
symmetrically, with the candidates $\rvx_{pr}$. 
Let
${\mathcal{A}_{\rvx} = \{\rvx_{pr} : \rvo_{pr} \neq \vzero\}}$ and
$\mathcal{A}_{\rvy} = \{\rvy_{qs} : \rvo_{qs} \neq \vzero\}$ denote the sets of
anchors. 
The alignment loss averages over both sets, as 
\begin{align}
\label{eqn:align}
    \mathcal{L}_{\mathrm{align}} &=
    \frac{\sum\limits_{\rvx_{pr} \in \mathcal{A}_{\rvx}} \ell_{\mathrm{NCE}}(\rvx_{pr})}{2\lvert \mathcal{A}_{\rvx}\rvert}
    + \frac{\sum\limits_{\rvy_{pr} \in \mathcal{A}_{\rvy}} \ell_{\mathrm{NCE}}(\rvy_{pr})}{2\lvert \mathcal{A}_{\rvy}\rvert}
\end{align}
While $\mathcal{L}_{\mathrm{align}}$ drives $\tilde{\rmX}_a$ for cross-modal
alignment, it can degrade the quality of the localized features of
$a$~\citep{mukhoti2023open, bleeker2024demonstrating, park2024rococo}. We
therefore regularize the projection of modality $A$ with Gram
anchoring~\citep{siméoni2025dinov3}, which preserves the pairwise similarity
structure between tokens of $a$ in $\rmX_a$
\ref{d:dense}. 

Let ${\rmX}'_a$ and $\tilde{\rmX}'_a$ denote $\rmX_a$
and $\tilde{\rmX}_a$ with each token $\ell_2$-normalized. The Gram anchoring loss of $a$, averaged over the batch, is

\begin{equation}
    \mathcal{L}_{\mathrm{gram}} = \frac{1}{n L_A^2} \sum_{p=1}^{n}
    \big\| \tilde{\rmX}'_{a_p} (\tilde{\rmX}'_{a_p})^\top
    - \rmX'_{a_p} (\rmX'_{a_p})^\top \big\|_F^2.
    \label{eqn:gram}
\end{equation}

\subsection{Steering Transformer}
\label{sec:steer}
\label{sec:architecture}

In this section, we explain how \method uses a transformer model~\citep{vaswani2017attention} to learn the dense relationships \ref{d:relational} between the tokens from the shared token space $\tilde{\rmX}_a$ and $\tilde{\rmY}_{b_r}$. We use an encoder-only transformer $F$~\citep{devlin2019bert}, which we call the \emph{steering transformer} that maps the combined sequence of $\Tilde{\rmX}_a$ and $\Tilde{\rmY}_{b_r}$ to a densely aligned sequence of representations $\rmZ_a \in \sR^{L_A \times d}$ and $\rmZ_{b_r} \in \sR^{L_B \times d}$, denoted as
\begin{align*}
[\rmZ_a;\, \rvz_{\rho_A};\, \rmZ_{b_r};\, \rvz_{\rho_B}]
    = F([\tilde{\rmX}_a + \rmP;\, \boldsymbol{\rho}_A;\,
    \tilde{\rmY}_{b_r};\, \boldsymbol{\rho}_B]),
\end{align*}
where $[\,\cdot\,;\,\cdot\,]$ denotes concatenation along the sequence length, $\rmP \in \sR^{L_A \times d}$ are sinusoidal positional encodings on the spatial locations of tokens of $a$, and $\boldsymbol{\rho}_A, \boldsymbol{\rho}_B \in \sR^{1 \times d}$ are learnable modality tokens~\citep{kim2021vilt, darcet2024vision}, and $\rvz_{\rho_A}, \rvz_{\rho_B} \in \sR^{1 \times d}$ are their outputs. We use fixed positional encodings for modality $A$ because of our assumption in \Cref{sec:problem} that domain $A$ has spatial properties like pixel grid of images or voxel grid of 3D point clouds. 
To train the steering transformer $F$ using dense supervision, we discard the outputs of the modality tokens $\rvz_{\rho_A}, \rvz_{\rho_B}$ and use the aligned token representations $\rmZ_a = \{\rvz_a^i\}_{i=1}^{L_A}$ and the last token $\rvz_{b_r} \triangleq \rmZ_{b_r}^{L_B}$. As defined in \Cref{def:alignment}, we use $\rmZ_a$ for downstream tasks that utilize dense aligned features. In the next section, we explain the training procedure.

\subsection{Training Procedure}
\label{sec:training}

In this section we describe training \method using soft segmentation as the learning task. In this task, we predict, for each token of $a \in A$, the fraction of its pixels (or points) that overlap with the segmentation mask that $b_{r} \in B$ specifies. Following SAM~3~\citep{carion2026sam}, we split this prediction into two quantities $\hat{\pi}_{r} \in \sR$ and $\hat{\boldsymbol{\omega}}_{r} \in \sR^{L_A}$ respectively as follows: 
\begin{enumerate}[label=(\roman*)]
    \item whether $b_r$ indicates any region in $a$ at all, based on the criterion $\rvo_{pr} \neq \vzero$, and
    \item given that $b_r$ is present in $a$, the fraction of the pixels (or points) of each token $\rvx_a^i$ that overlap with the mask, indicated by $\omega_{r}^i$.
\end{enumerate}
Since the overlap is zero whenever $b_r$ is absent from $a$, by the law of total probability, the soft segmentation of a token $\rvx_{a}^i$ specified by $b_{r}$ can be written as
\begin{align}
    \hat{o}_{r}^i &= \sigma(\hat{\pi}_{r})\, \sigma(\hat{\omega}_{r}^i),
    \label{eqn:soft_seg}
\end{align}
where $\sigma(\cdot)$ is the logistic function.

In \method, the presence $\hat{\pi}_{r}$ and overlap $\hat{\omega}_{r}^i$ are predicted using separate MLP heads denoted for $i = 1, \dots, L_A$ as
\begin{align}
    \hat{\pi}_{r} &= h_{\mathrm{pres}}\big(\rmZ_a, \rvz_{b_r}\big), \quad
\hat{\omega}_{r}^i = h_{\mathrm{ovl}}\big(\rvz_a^i, \rvz_{b_r}\big). 
\end{align}

We train $h_{\mathrm{pres}}$ and $h_{\mathrm{ovl}}$ with separate objectives. 
Let $g_{pr} = \mathds{1}[\rvo_{pr} \neq \vzero]$ indicate whether $b_{pr}$ specifies a
non-empty mask in $a_p$ in a training batch. The objective for $h_{\mathrm{pres}}$ 
has two components:
\begin{enumerate}[nosep,label=(\roman*),wide, labelindent=0pt]
    \item \textbf{Presence classification.} For each sample
    $(a_p, b_{pr}, \rvo_{pr})$, we predict $g_{pr}$ with the binary cross-entropy loss
    \begin{align}
        \mathcal{L}_{\mathrm{cls}} = \frac{1}{nm} \sum\limits_{p=1}^n \sum\limits_{r=1}^m \mathrm{BCE}\big(\sigma(\hat{\pi}_{pr}), g_{pr}\big)
    \end{align}

    \item \textbf{Presence ranking.} To prevent the model from predicting presence from $a_p$ alone~\citep{bleeker2024demonstrating, park2024rococo}, we require that a positive pair has a higher presence logit than a negative pair. For samples $(a_p, b_{pr}, \rvo_{pr})$ and $(a_p, b_{ps}, \rvo_{ps})$ with $g_{pr}=1$ and $g_{ps} = 0$, we use the pairwise logistic ranking loss
\end{enumerate}
    \begin{align}\nonumber
    \ell_{\mathrm{rank}}(a_p) &= \frac{\sum\limits_{r=1}^{m} \sum\limits_{s=1}^{m}
    g_{pr}(1 - g_{ps})\,\mathrm{softplus}(\hat{\pi}_{ps} - \hat{\pi}_{pr})}
    {\sum\limits_{r=1}^{m} \sum\limits_{s=1}^{m}
    g_{pr}(1 - g_{ps})},\\ 
\mathcal{L}_{\mathrm{rank}} &= \frac{1}{n} \sum_{p=1}^{n}
    \ell_{\mathrm{rank}}(a_p)
    \end{align}
    
For $h_{\mathrm{ovl}}$, we train only on positive samples ($g_{pr} = 1$), since it
models the overlap conditioned on presence. For each token $i$, we regress the
fractional overlap $o_{ab}^i$ with
\begin{align}
    \mathcal{L}_{\mathrm{ovl}} =
\frac{\sum\limits_{p=1}^{n} \sum\limits_{r=1}^{m} g_{pr}\,
\frac{1}{L_A} \sum\limits_{i=1}^{L_A}
\mathrm{BCE}\big(\sigma(\hat{\omega}_{pr}^i),\, o_{pr}^i\big)}
{\sum_{p=1}^{n} \sum_{r=1}^{m} g_{pr}},
\end{align}
The total loss is 
\begin{equation}
\label{eqn:total_loss}
    \begin{aligned}
     \mathcal{L}_{\mathrm{total}} &=\lambda_{\mathrm{align}}\mathcal{L}_{\mathrm{align}} + \lambda_{\mathrm{gram}}\mathcal{L}_{\mathrm{gram}}\\
     &+\lambda_{\mathrm{cls}}\mathcal{L}_{\mathrm{cls}} + \lambda_{\mathrm{rank}}\mathcal{L}_{\mathrm{rank}} + \lambda_{\mathrm{ovl}}\mathcal{L}_{\mathrm{ovl}} ,
\end{aligned}
\end{equation}
where 
$\lambda_\bullet$ are scalar weights.

\subsection{Extending \method to Spatial Modalities}
\label{sec:spatial}
We now let $B$ have spatial properties, with
Sonata~\citep{wu2025sonata} as $\Phi_A$ and
DINOv3~\citep{siméoni2025dinov3} as $\Phi_B$, so that $a$ is the point
cloud of an indoor scan and $b$ is an image. Only
the training data, the labels of the contrastive loss, the pooled
token of $b$, and the positional encodings change. Each $b_r$ is an RGB frame of ScanNet~\citep{dai2017scannet}, and
$o^i_r$ is the fraction of the points of $\rvx^i_a$ visible in $b_r$,
computed from the camera pose, intrinsics, and depth map. A frame of
another scan has $\rvo_r = \vzero$. A training sample is therefore 
$\big(a, \{(b_r, \rvo_r)\}_{r=1}^{R}\big)$. Without the classes $\mathcal{C}_r$, we label a pair of frames by the
IoU of the tokens of $a_p$ visible in each
(\Cref{tab:labels_spatial}). 
Two frames of the
same scan are positives if $\mathrm{IoU} \geq \delta$, negatives if
$\mathrm{IoU} = 0$, and unlabeled otherwise. A frame of another scan
is a negative. We represent $b$ by the \texttt{[CLS]} token, which
DINOv3 trains to represent the whole image. We add 2D sinusoidal
positional encodings $\rmP_B \in \sR^{L_B \times d}$ to the image
patch tokens but not to \texttt{[CLS]}, so the input of $F$ becomes
$\big[\tilde{\rmX}_a + \rmP;\; \boldsymbol{\rho}_A;\;
\tilde{\rmY}_{b_r} + \rmP_B;\; \boldsymbol{\rho}_B\big]$. More in \Cref{app:impl:3dimg}.

\section{Experiments}
\label{sec:experiments}
\begin{table*}[t]
\centering
\small
\setlength{\tabcolsep}{.35em}
\begin{tabular}{lcc c cccccccc c}
\toprule
\textbf{Method} & \textbf{Visual Encoder} & \textbf{Text Encoder} & & V20 & V21 & Object & C59 & C60 & Stuff & City & ADE & \textbf{Avg} \\
\midrule
MaskCLIP~\cite{zhou2022extract} & CLIP & CLIP & & 29.4 & 23.3 & 7.2 & 12.4 & 11.7 & 8.8 & 11.5 & 7.2 & 13.9 \\
SCLIP~\cite{wang2024sclip} & CLIP & CLIP & & 70.6 & 44.0 & 26.9 & 25.2 & 22.3 & 17.6 & 21.3 & 10.9 & 29.9 \\
ClearCLIP~\cite{lan2024clearclip} & CLIP & CLIP & & 80.0 & - & - & 29.6 & - & 19.9 & 27.9 & 15.0 & - \\
NACLIP~\cite{hajimiri2025pay} & CLIP & CLIP & & 78.7 & 52.2 & 29.9 & 32.1 & 28.7 & 21.4 & 31.4 & 17.3 & 36.5 \\
\texttt{dino.txt}~\cite{jose2025dinov2} & DINOv2(reg) & Custom & & 62.1 & - & - & 30.9 & - & 20.9 & 32.1 & 20.6 & - \\
FreeDA~\cite{barsellotti2024training} & DINOv2 & CLIP & & 71.8 & 44.9 & 24.6 & 35.4 & 31.1 & 24.2 & 32.3 & 19.4 & 35.5 \\
FreeDA~\cite{barsellotti2024training} & CLIP+DINOv2 & CLIP & & 85.7 & 44.1 & 33.9 & 39.7 & 34.8 & 26.3 & 33.6 & 21.4 & 39.9 \\
ProxyCLIP~\cite{lan2024proxyclip} & CLIP+DINOv2(reg) & CLIP & & 85.2 & 56.6 & 36.7 & 36.2 & 33.0 & 24.6 & 35.2 & 21.6 & 41.1 \\
ProxyCLIP~\citep{lan2024proxyclip} & CLIP+DINOv3 & CLIP & & 84.2 & 63.2 & 39.5 & 40.1 & 37.7 & 27.0 & 35.7 & 20.5 & 43.5 \\
ProxyCLIP~\cite{lan2024proxyclip} & CLIP+DINO & CLIP & & 83.2 & 60.6 & 39.2 & 37.7 & 34.5 & 25.6 & 40.1 & 22.6 & 42.9 \\
Talk2DINO~\citep{barsellotti2025talking} & DINOv2(reg) & CLIP & & 87.1 & 60.1 & 37.6 & 39.1 & 34.2 & 27.0 & 35.8 & 21.1 & 42.8 \\
Talk2DINO~\citep{barsellotti2025talking} & DINOv3 & CLIP & & 87.7 & 65.9 & 48.6 & 43.0 & 37.9 & {32.6} & {40.8} & 24.2 & 47.6 \\

\texttt{dino.txt}~\citep{jose2025dinov2,siméoni2025dinov3} & DINOv3 & Custom & & 90.3 & - & - & 34.1 & - & 26.0 & 36.9 & \second{24.7} & - \\
DINOde~\citep{yoon2026dinode} & DINOv3 & OpenCLIP & & 91.1 & 69.2 & 48.0 & \second{44.5} & \second{40.7} & 31.6 & \best{45.4} & \best{25.4} & 49.5 \\
\midrule
\ours & DINOv2 & RoBERTa-L & & 96.5 & 83.8 & 62.6 & 41.8 & 36.9 & 28.9 & 37.8 & 17.7 & 50.8 \\
\ours & DINOv3 & RoBERTa-L & & \best{96.8} & \best{85.3} & \second{65.1} & 42.8 & 37.4  & 30.9 & \second{44.8}  & 19.7 &  52.9\\

\ours & DINOv2 & Qwen-Emb & & \second{96.6} & 84.4 & 63.4 & 42.2 & 39.3 & 33.1 & 43.4 & 21.7 & \second{53.0} \\
\ours & DINOv3 & Qwen-Emb & & \best{96.8} & \second{85.1} & \best{65.6} & 42.6 & 38.1 & \second{33.4} & 41.5 & 21.0 &  \second{53.0}\\
\ours & DINOv2 & CLIP & & 96.4 & 83.5 & 63.0 & 42.9 & 39.2 & \second{33.4} & 38.6 & 21.0 & 52.3\\

\ours & DINOv3 & CLIP  & & \best{96.8} & {84.5} & {64.8} & \best{46.4} & \best{41.6} & \best{35.3} & 44.6 & 23.2 &  \best{54.6}\\
\bottomrule
\end{tabular}

\caption{\textbf{OVS of Images.} mIoU with
ViT-L image encoders, sliding-window inference. \best{Best} and \second{2\textsuperscript{nd} best}
are highlighted.}
\label{tab:ovs_2d}
\vspace{-0.1in}
\end{table*}

In this section, we apply \method to frozen image, text, and 3D point
cloud encoders. We answer the following questions based on the desiderata
\ref{d:space}-\ref{d:relational}:

\begin{enumerate}[label=\textbf{(D\arabic*)}, leftmargin=*]
  \item\label{rq1} Can two frozen, separately pretrained encoders of
  different modalities and without paired data, be brought into a
  common token space?

  \item\label{rq3} Does dense alignment preserve the structure that makes the
  frozen spatial encoder valuable?

    \item\label{rq2} Does relating all tokens jointly localize $b$ in $a$ more accurately than comparing them independently?
\end{enumerate}

\noindent Together, these questions test whether \method achieves the dense
alignment of \Cref{def:alignment}. We answer them with
open-vocabulary segmentation (OVS)  (\Cref{sec:exp_images}, \ref{sec:exp_3d}), feature localization quality (\Cref{sec:knn_purity}), followed by ablations (\Cref{sec:ablations}) and qualitative results
(\Cref{sec:qualitative}).

\vspace{0.05in}
\noindent\textbf{Common Setup.} All experiments use the same design for \method and differ only in the
encoders, the training data, and the width of the steering transformer. 
We keep both encoders frozen and train \method in two stages. 
First, we train only the projections $\rmW_A$ and $\rmW_B$ with
$\mathcal{L}_\mathrm{align}$ and $\mathcal{L}_\mathrm{gram}$, so that the steering transformer starts from a shared token space. Then, we train all components with $\mathcal{L}_\mathrm{total}$ (\cref{eqn:total_loss}). More details are in \Cref{app:impl:2d}.

\subsection{Open Vocabulary Segmentation of Images}
\label{sec:exp_images}
In this task, a model assigns one class of a fixed set of classes to every pixel of an image.
Open-vocabulary segmentation names the classes as text at test time. We report the mean intersection over union (mIoU) over the classes.

\vspace{0.05in}
\noindent\textbf{Setup.} We align images with text, using DINOv2~\cite{oquab2024dinov} and
DINOv3~\cite{siméoni2025dinov3} as $\Phi_A$. As $\Phi_B$, we use
RoBERTa-L~\cite{liu2019roberta} and
Qwen3-Embedding~\cite{zhang2025qwen3}, trained on text alone, and the
CLIP text encoder~\cite{radford2021learning}, trained on image-text
pairs. We train on gRefCOCO~\cite{liu2023gres} and
SA-Co/Gold~\cite{carion2026sam} (\Cref{app:impl:2d}), and we assign each
pixel the class with the highest soft segmentation probability
$\hat{o}^i_r$. Wherever applicable, a pixel
is assigned as background if no class reaches $\hat{o}^i_r \geq 0.5$.

\vspace{0.05in}
\noindent\textbf{Datasets.} We evaluate on six semantic segmentation benchmarks, namely VOC~\cite{everingham2015pascal}, Pascal Context~\cite{mottaghi2014role}, COCO-Stuff~\cite{caesar2018coco}, COCO-Object~\citep{caesar2018coco}, Cityscapes~\cite{cordts2016cityscapes} and ADE20K~\cite{zhou2017scene,zhou2019semantic}. VOC and Context each have two settings, one with background class (V21, C60) and one without (V20, C59). The background class is harder to predict, because it has no description of its own and covers everything that the class names leave out. More in \Cref{app:impl:2d:datasets}.

\vspace{0.05in}
\noindent\textbf{Baselines. } We compare against
training-free CLIP methods~\cite{zhou2022extract,wang2024sclip,lan2024clearclip,hajimiri2025pay},
methods that combine DINO with CLIP~\cite{barsellotti2024training,lan2024proxyclip},
and methods that train a DINO-text alignment~\cite{barsellotti2025talking,jose2025dinov2,yoon2026dinode}
(\Cref{app:impl:2d:baselines}). 
All methods use 
sliding-window inference (\Cref{app:impl:2d:inference}) and different encoders if applicable.
All baselines score each image token against the text embedding by similarity and keep the best match. 
There exists no prior work with frozen encoders trained on gRefCOCO for this task or making separate predictions, so this is the closest comparison.

\vspace{0.05in}
\noindent\textbf{Results.} \Cref{tab:ovs_2d} shows that our flexible \method framework outperforms the strongest baseline, DINOde~\citep{yoon2026dinode}, in average mIoU~\ref{rq1}, even with text encoders that lack prior vision alignment~(\citep{liu2019roberta,zhang2025qwen3}). 
For the challenging case of background class prediction (change from V20 to V21), \method looses significantly less performance than any other baseline due to the presence prediction which discards absent classes (\Cref{fig:presence_gain})~\ref{rq2}. 
We report the general performance of our presence predictor in~\Cref{tab:gres}.
Cityscapes and ADE20K are especially challenging for our method due to thin objects that receive low soft-segmentation scores due to low coverage of a token (\eg ``poles''), and near-synonymous labels like ``seat'' and ``chair''. 
Our results are competitive nevertheless, examples can be seen in \Cref{app:qualitative}.
Overall, we observe two trends. First, for a fixed visual encoder, a stronger text encoder yields better dense alignment (Qwen-Emb over RoBERTa-L), and a text-image encoder (CLIP) improves it further. Second, for a fixed text encoder, a stronger image encoder (DINOv3) yields better dense alignment compared to a weaker one (DINOv2), which matches our goal of preserving the feature quality of the backbone~\ref{rq3}.

\subsection{Open-Vocabulary Segmentation of 3D Scenes}
\label{sec:exp_3d}
This task is comparable to \Cref{sec:exp_images} but assigns classes to 3D points instead of pixels. 
More details about the implementation, datasets and competitors are in \Cref{app:impl:3d}. 

\vspace{0.05in}
\noindent\textbf{Setup \& Baselines.} We align 3D point clouds with text, using Sonata~\cite{wu2025sonata}
as $\Phi_A$ and the Recap-CLIP text encoder~\cite{li2025what} as
$\Phi_B$. Each token is a 10\,cm cube of the scene, and its positional
encoding encodes the center of the cube. We train on
ScanNet~\cite{dai2017scannet} scenes with the descriptions of
Multi3DRefer~\cite{zhang2023multi3drefer}, each of which refers to
zero, one, or several objects. We compare against methods that distill 2D vision-language
features into a 3D encoder~\cite{peng2023openscene} and methods that
train a 3D encoder on captions from 2D
models~\cite{Ding_2023_CVPR,yang2024regionplc,Jiang_2024_CVPR,lee2025mosaic3d}
(\Cref{app:impl:3d:baselines}). 

\vspace{0.05in}
\noindent\textbf{Results.}
\method has the highest f-mIoU on three of the four datasets (\Cref{tab:ovs_3d}), although its 3D encoder is frozen and pretrained on point clouds alone.
On ScanNet200 and Matterport3D, \method has a higher f-mIoU but a lower f-mAcc than Mosaic3D~\citep{lee2025mosaic3d}.
The presence head causes this trade-off by removing every point of a class it predicts as absent. This reduces wrong assignments but mislabels points whenever the presence is wrong.
The architecture and losses are those of text-image alignment, so the entire pipeline generalizes to a second modality.

\begin{table}[t]
\centering
\scriptsize
\resizebox{\linewidth}{!}{%
\begin{tabular}{l cc cc cc cc}
\toprule
& \multicolumn{2}{c}{ScanNet20~\citep{dai2017scannet}} & \multicolumn{2}{c}{ScanNet++~\citep{yeshwanth2023scannet++}} & \multicolumn{2}{c}{Matterport3D~\citep{Matterport3D}} & \multicolumn{2}{c}{ScanNet200~\citep{rozenberszki2022language}} \\
\cmidrule(lr){2-3} \cmidrule(lr){4-5} \cmidrule(lr){6-7} \cmidrule(lr){8-9}
\textbf{Method} & mIoU & mAcc & mIoU & mAcc & mIoU & mAcc & mIoU & mAcc \\
\midrule
OpenScene-3D$^\dagger$~\cite{peng2023openscene} & 57.5 & 72.4 & 8.8 & 14.7 & 5.7 & 10.7 & 6.4 & 12.2 \\
PLA~\cite{Ding_2023_CVPR} & 19.1 & 41.5 & - & - & - & - & 1.8 & 3.1 \\
RegionPLC$^\flat$~\cite{yang2024regionplc} & 55.6 & 76.3 & 11.3 & 20.1 & 6.2 & 13.3 & 9.2 & 16.4 \\
OV3D~\cite{Jiang_2024_CVPR} & 64.0 & 76.3 & - & - & - & - & 8.7 & - \\
Mosaic3D~\cite{lee2025mosaic3d} & \second{65.0} & \second{82.5} & \best{16.2} & \best{27.1} & \second{8.6} & \best{17.8} & \second{13.0} & \best{24.5} \\
\midrule
\ours (Sonata~\citep{wu2025sonata}) & \best{74.4} & \best{84.8} & \second{12.6} & \second{20.9} & \best{10.0} & \second{16.5} & \best{14.7} & \second{21.1} \\
\bottomrule
\end{tabular}%
}
\caption{\textbf{OVS of 3D scenes}. All methods use ScanNet and Recap-CLIP. $^\dagger$Official checkpoint.
$^\flat$Reproduced by Mosaic3D. \best{1\textsuperscript{st}}, \second{2\textsuperscript{nd}}.}
\label{tab:ovs_3d}
\vspace{-0.1in}
\end{table}

\subsection{Spatial Structure of Aligned Tokens}
\label{sec:knn_purity}

In \Cref{tab:knn_purity}, we measure the spatial structure of token features $\{\rvx_a^i\}_{i=1}^{L_A}$ with neighborhood purity (NP@$k$), by computing the fraction of $k$-nearest neighbors of $\rvx_a^i$ that have the same ground-truth segmentation label. We compute this fraction for every token of a given image, and report the average on Pascal VOC~\citep{everingham2015pascal} and  COCO-Stuff~\citep{caesar2018coco}. We observe that the features in our shared token space $\tilde{\rmX}_a$ and steered tokens $\rmZ_a$ of \method semantically and spatially agree with ground truth labels on each dataset similar to the frozen backbone $\Phi_A$ (DINOv3), while methods with caption-level supervision degrade their spatial structure~\ref{rq3}.  

\subsection{Ablations}
\label{sec:ablations}
\begin{figure*}[t]
  \centering
  \begin{tikzpicture}[
      tile/.style={inner sep=0pt, outer sep=0pt, anchor=north west},
      tag/.style={anchor=north west, font=\scriptsize,
                  inner xsep=3pt, inner ysep=2.6pt, outer sep=2pt, align=center,
                  text height=4.7pt, text depth=0pt,
                  fill=white, fill opacity=0.9, text opacity=1, rounded corners=1.5pt},
      rowlab/.style={font=\footnotesize\bfseries, rotate=90, anchor=south, inner sep=3pt},
      inset/.style={anchor=south west, inner sep=0pt, outer sep=0pt, draw=black!70, line width=0.4pt}]
    \def\gap{2pt}
    \def\labw{12pt} 
    \pgfmathsetlengthmacro{\wA}{(0.95*\textwidth - \labw - 4*\gap)/5} 
    \pgfmathsetlengthmacro{\wQ}{0.33*\wA}                

    \foreach \file/\name [count=\i from 0] in {
        image3/Image, gt3/Ground Truth, dinotxt3/\texttt{dino.txt}, dinode3/DINOde, ours3/\method} {
      \node[tile] (a\i) at ({\i*(\wA+\gap)}, 0)
        {\includegraphics[width=\wA]{fig/qualitative/\file.pdf}};
      \node[tag] at (a\i.north west) {\name};
    }

    \node[rowlab] at (a0.west) {2D};

    \foreach \file/\name [count=\i from 0] in {
        scene0211_orig/Scene, scene0211_gt/Ground Truth, scene0211_mosaic3d/Mosaic3D,
        scene0211_ours/\method, scene0211_imageq/\method{,} image query} {
      \node[tile] (b\i) at ([xshift={\i*(\wA+\gap)}, yshift=-\gap]a0.south west)
        {\includegraphics[width=\wA]{fig/qualitative/\file.pdf}};
      \node[tag] at (b\i.north west) {\name};
    }
    \node[rowlab] at (b0.west) {3D};
    \node[inset] at ([shift={(1.5pt,1.5pt)}]b4.south west)
      {\includegraphics[width=\wQ]{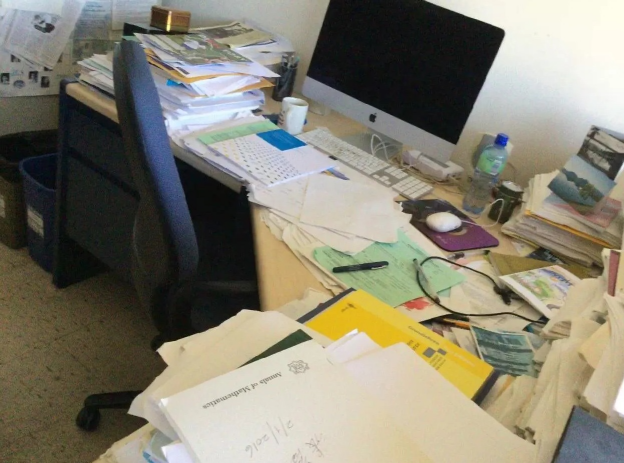}};
  \end{tikzpicture}
  \caption{\textbf{Qualitative comparison} on images (top) and 3D scenes
(bottom). On images, \texttt{dino.txt}~\citep{jose2025dinov2,siméoni2025dinov3} and DINOde~\citep{yoon2026dinode} assign the tracks and the
overhead line structures to the train, whereas \method segments only
the train. On ScanNet~\citep{dai2017scannet}, Mosaic3D~\cite{lee2025mosaic3d} assigns part of the right cabinet to a
wrong class whereas \method
labels the cabinet correctly. Points without a ScanNet20~\citep{dai2017scannet} annotation
keep their original colors in the ground truth. In the last panel,
\method localizes in the scene (red) the region shown in the query
image (inset).}
  \label{fig:qualitative}
  \vspace{-0.1in}
\end{figure*}
\begin{table}[t]
  \centering
  \footnotesize
  \begin{tabular}{lcc}
    \toprule
    Method & V21 & Stuff \\
    \midrule
    \emph{Frozen \ac{ssl}} & \\
    DINOv3~\citep{siméoni2025dinov3} $\Phi_A$ & \second{0.952} & \best{0.932} \\
    \midrule
    \emph{Caption-level Supervision} & \\
    CLIP~\citep{radford2021learning} & 0.814 & 0.791 \\
    SigLIP2~\citep{tschannen2025siglip} & 0.711 & 0.723 \\
    \texttt{dino.txt}~\citep{jose2025dinov2,siméoni2025dinov3} & 0.941 & 0.914 \\
    \midrule
    \emph{Dense Supervision} & \\
    \method, shared token space $\tilde{\rmX}_a$ & \best{0.953} & \second{0.931} \\
    \method, steered tokens $\rmZ_a$ & 0.951 & \best{0.932} \\
    \bottomrule
  \end{tabular}
\caption{\textbf{Neighborhood purity (NP@$10$)}, measuring the spatial structure of token features. \best{Best} and \second{2\textsuperscript{nd} best} are highlighted.}
 \label{tab:knn_purity}
 \vspace{-0.15in}
\end{table}

We ablate the loss terms of \cref{eqn:total_loss} in the DINOv3 and
CLIP setting in \Cref{tab:loss_ablation}.
Without a learned shared token space using  
$\mathcal{L}_\mathrm{align}$, the steering transformer alone has to
relate the tokens of both encoders, resulting an average relative performance degredation by 13.9\% \ref{rq1}.
We further observe that the Gram regularizer is effective when $\mathcal{L}_\mathrm{align}$ is used~\ref{rq3}. $\mathcal{L}_\mathrm{rank}$ plays a significant role when OVS labels have frequently co-occuring classes like ``road'' and ``traffic sign'' in Cityscapes dataset~\ref{rq2}. We notice that the performance drop of \method concentrates around the above categories, due to learning shortcuts from images alone~\citep{bleeker2024demonstrating,park2024rococo,yuksekgonul2023when}. 
\Cref{app:ablations} further ablates the positional encodings, the
two-stage training, and dense against caption-level supervision, and design of presence detection.

\subsection{Qualitative Results}
\label{sec:qualitative}

\Cref{fig:qualitative} shows one example for each of our three
settings. On the image, \texttt{dino.txt}~\citep{jose2025dinov2} and DINOde~\citep{yoon2026dinode} assign the tracks and the
overhead lines to the train.
A train
appears on tracks and under overhead lines in most images, and a
caption does not state which tokens belong to the train, so
caption-level supervision~\cite{bleeker2024demonstrating,park2024rococo,yuksekgonul2023when} can align the word ``train'' with all three.
\method trains with dense supervision and assigns only the tokens of
the train \ref{rq2}. On the 3D scene, Mosaic3D~\citep{lee2025mosaic3d} assigns parts of a cabinet to wrong classes, and \method labels the cabinet
correctly. With an image as $b$ (\Cref{sec:spatial}), \method
localizes the part of the scene that is visible in the image. More examples in \Cref{app:qualitative}.

\section{Conclusion}
\label{sec:conclusion}
\begin{table}[t]
\centering
\footnotesize
\begin{tabular}{l|ccccc}
\toprule
Objective & C59 & C60 & Stuff & City & ADE \\
\midrule
$\mathcal{L}_{\mathrm{total}}$ & \best{46.4} & \best{41.6} & \best{35.3} & \best{44.6} & \best{23.2} \\
\midrule
w/o $\mathcal{L}_{\mathrm{align}}$ & 41.3 & 37.2 & 34.0 & 31.9 & 19.6 \\
w/o $\mathcal{L}_{\mathrm{align}}$, $\mathcal{L}_{\mathrm{gram}}$ & 41.1 & 36.9 & 34.1 & 35.3 & 19.7 \\
w/o $\mathcal{L}_{\mathrm{gram}}$ & 44.3 & 40.2 & \second{35.1} & \second{43.2} &  22.3\\
w/o $\mathcal{L}_{\mathrm{rank}}$ & \second{45.7} & \second{41.5}  & \second{35.1} & 39.7 &  \second{22.4}\\
\bottomrule
\end{tabular}
\caption{\textbf{Ablation of the loss terms} of
\cref{eqn:total_loss}, with DINOv3 and CLIP. \best{Best} and
\second{2\textsuperscript{nd} best} results are highlighted.}
\label{tab:loss_ablation}
\vspace{-0.15in}
\end{table}
We presented \method, a framework for dense cross-modal alignment of frozen, separately pretrained encoders. 
\method projects tokens of both encoders into a learned, shared space, where they are related with a transformer, and predicts whether the content of the descriptive modality is even present in the other before predicting the localization. 
The same design can align text with images and 3D point clouds, as well as images to 3D scenes. Relating all tokens while preserving their spatial structure enables \method to outperform approaches relying solely on global text embeddings and accurately detect when an expression has no correspondence in the input; a case where most alignment methods struggle. These results show that frozen encoders can be effectively aligned without sacrificing feature structures that are specific to each modality and not necessarily shared.

\noindent\textbf{Limitations.} Our method requires a dense soft-segmentation as supervision, which is not as readily available as image-caption pairs. Learning from weaker supervision is a promising direction for future work, but solutions may depend more heavily on the chosen modalities.


\section*{LLM Usage Statement}
\label{sec:llm}
The authors used LLMs like Claude Opus and ChatGPT for writing, grammatical, and programming assistance, arranging figures using tikz, \LaTeX~formatting, and assistance in identifying relevant literature. However, the authors did not use fully autonomous LLM agents to produce the research idea or to conduct the experiments. The authors verified every piece of work and take full responsibility of the content.

\section*{Acknowledgements}
\label{sec:ack}
This work has been partially supported by the project “Society-Aware Machine Learning: The paradigm shift demanded by society to trust machine learning,” funded by the European Union and led by Isabel Valera (ERC-2021-STG, SAML, 101040177). Huyen Vo also acknowledges her membership in the CS@Max Planck doctoral program. Views and opinions expressed are, however, those of the author(s) only and do not necessarily reflect those of the European Union or the European Research Council Executive Agency. Neither the European Union nor the granting authority can be held responsible for them. Zorah L\"ahner is supported by the DFG Sachbeihilfe grant LA 5191/2-1. Ipsit Mantri thanks Daniele Baieri for his feedback and suggestions on the figures and qualitative results, and for discussions on the background of 3D point cloud encoders.

{
    \small
    \bibliographystyle{ieeenat_fullname}
    \bibliography{main}

\begin{thebibliography}{95}
\providecommand{\natexlab}[1]{#1}
\providecommand{\url}[1]{\texttt{#1}}
\expandafter\ifx\csname urlstyle\endcsname\relax
  \providecommand{\doi}[1]{doi: #1}\else
  \providecommand{\doi}{doi: \begingroup \urlstyle{rm}\Url}\fi

\bibitem[Assran et~al.(2023)Assran, Duval, Misra, Bojanowski, Vincent, Rabbat, LeCun, and Ballas]{assran2023self}
Mahmoud Assran, Quentin Duval, Ishan Misra, Piotr Bojanowski, Pascal Vincent, Michael Rabbat, Yann LeCun, and Nicolas Ballas.
\newblock Self-supervised learning from images with a joint-embedding predictive architecture.
\newblock In \emph{CVPR}, pages 15619--15629. IEEE, 2023.

\bibitem[Barsellotti et~al.(2024)Barsellotti, Amoroso, Cornia, Baraldi, and Cucchiara]{barsellotti2024training}
Luca Barsellotti, Roberto Amoroso, Marcella Cornia, Lorenzo Baraldi, and Rita Cucchiara.
\newblock Training-free open-vocabulary segmentation with offline diffusion-augmented prototype generation.
\newblock In \emph{CVPR}, pages 3689--3698. IEEE, 2024.

\bibitem[Barsellotti et~al.(2025)Barsellotti, Bianchi, Messina, Carrara, Cornia, Baraldi, Falchi, and Cucchiara]{barsellotti2025talking}
Luca Barsellotti, Lorenzo Bianchi, Nicola Messina, Fabio Carrara, Marcella Cornia, Lorenzo Baraldi, Fabrizio Falchi, and Rita Cucchiara.
\newblock Talking to dino: Bridging self-supervised vision backbones with language for open-vocabulary segmentation.
\newblock In \emph{ICCV}, pages 22025--22035. IEEE, 2025.

\bibitem[Bica et~al.(2024)Bica, Ilic, Bauer, Erdogan, Bo\v{s}njak, Kaplanis, Gritsenko, Minderer, Blundell, Pascanu, and Mitrovic]{sparcbica24a}
Ioana Bica, Anastasija Ilic, Matthias Bauer, Goker Erdogan, Matko Bo\v{s}njak, Christos Kaplanis, Alexey~A. Gritsenko, Matthias Minderer, Charles Blundell, Razvan Pascanu, and Jovana Mitrovic.
\newblock Improving fine-grained understanding in image-text pre-training.
\newblock In \emph{ICML}, pages 3974--3995. PMLR, 2024.

\bibitem[Bleeker et~al.(2024)Bleeker, Hendriksen, Yates, and de~Rijke]{bleeker2024demonstrating}
Maurits Bleeker, Mariya Hendriksen, Andrew Yates, and Maarten de Rijke.
\newblock Demonstrating and reducing shortcuts in vision-language representation learning.
\newblock \emph{TMLR}, 2024.

\bibitem[Caesar et~al.(2018)Caesar, Uijlings, and Ferrari]{caesar2018coco}
Holger Caesar, Jasper Uijlings, and Vittorio Ferrari.
\newblock Coco-stuff: Thing and stuff classes in context.
\newblock In \emph{CVPR}, pages 1209--1218. IEEE, 2018.

\bibitem[Carion et~al.(2026)Carion, Gustafson, Hu, Debnath, Hu, Suris Coll-Vinent, Ryali, Alwala, Khedr, Huang, et~al.]{carion2026sam}
Nicolas Carion, Laura Gustafson, Yuan-Ting Hu, Shoubhik Debnath, Ronghang Hu, Didac Suris Coll-Vinent, Chaitanya Ryali, Kalyan~Vasudev Alwala, Haitham Khedr, Andrew Huang, et~al.
\newblock Sam 3: Segment anything with concepts.
\newblock In \emph{ICLR}, 2026.

\bibitem[Caron et~al.(2021)Caron, Touvron, Misra, J{\'e}gou, Mairal, Bojanowski, and Joulin]{caron2021emerging}
Mathilde Caron, Hugo Touvron, Ishan Misra, Herv{\'e} J{\'e}gou, Julien Mairal, Piotr Bojanowski, and Armand Joulin.
\newblock Emerging properties in self-supervised vision transformers.
\newblock In \emph{ICCV}, pages 9630--9640. IEEE, 2021.

\bibitem[Chang et~al.(2017)Chang, Dai, Funkhouser, Halber, Niessner, Savva, Song, Zeng, and Zhang]{Matterport3D}
Angel Chang, Angela Dai, Thomas Funkhouser, Maciej Halber, Matthias Niessner, Manolis Savva, Shuran Song, Andy Zeng, and Yinda Zhang.
\newblock {Matterport3D}: Learning from {RGB-D} data in indoor environments.
\newblock \emph{International Conference on 3D Vision (3DV)}, 2017.

\bibitem[Changpinyo et~al.(2021)Changpinyo, Sharma, Ding, and Soricut]{changpinyo2021conceptual}
Soravit Changpinyo, Piyush Sharma, Nan Ding, and Radu Soricut.
\newblock Conceptual 12m: Pushing web-scale image-text pre-training to recognize long-tail visual concepts.
\newblock In \emph{CVPR}, pages 3557--3567. IEEE, 2021.

\bibitem[Chen et~al.(2020{\natexlab{a}})Chen, Chang, and Nie{\ss}ner]{chen2020scanrefer}
Dave~Zhenyu Chen, Angel~X. Chang, and Matthias Nie{\ss}ner.
\newblock {ScanRefer}: {3D} object localization in {RGB-D} scans using natural language.
\newblock In \emph{ECCV}, pages 202--221. Springer, 2020{\natexlab{a}}.

\bibitem[Chen et~al.(2020{\natexlab{b}})Chen, Kornblith, Norouzi, and Hinton]{chen2020simple}
Ting Chen, Simon Kornblith, Mohammad Norouzi, and Geoffrey Hinton.
\newblock A simple framework for contrastive learning of visual representations.
\newblock In \emph{ICML}, pages 1597--1607. PmLR, 2020{\natexlab{b}}.

\bibitem[Cho et~al.(2024)Cho, Shin, Hong, Arnab, Seo, and Kim]{cho2024cat}
Seokju Cho, Heeseong Shin, Sunghwan Hong, Anurag Arnab, Paul~Hongsuck Seo, and Seungryong Kim.
\newblock Cat-seg: Cost aggregation for open-vocabulary semantic segmentation.
\newblock In \emph{CVPR}, pages 4113--4123. IEEE, 2024.

\bibitem[Cordts et~al.(2016)Cordts, Omran, Ramos, Rehfeld, Enzweiler, Benenson, Franke, Roth, and Schiele]{cordts2016cityscapes}
Marius Cordts, Mohamed Omran, Sebastian Ramos, Timo Rehfeld, Markus Enzweiler, Rodrigo Benenson, Uwe Franke, Stefan Roth, and Bernt Schiele.
\newblock The cityscapes dataset for semantic urban scene understanding.
\newblock In \emph{CVPR}, pages 3213--3223, 2016.

\bibitem[Dai et~al.(2017)Dai, Chang, Savva, Halber, Funkhouser, and Nie{\ss}ner]{dai2017scannet}
Angela Dai, Angel~X Chang, Manolis Savva, Maciej Halber, Thomas Funkhouser, and Matthias Nie{\ss}ner.
\newblock Scannet: Richly-annotated 3d reconstructions of indoor scenes.
\newblock In \emph{CVPR}, pages 2432--2443. IEEE, 2017.

\bibitem[Darcet et~al.(2024)Darcet, Oquab, Mairal, and Bojanowski]{darcet2024vision}
Timoth{\'e}e Darcet, Maxime Oquab, Julien Mairal, and Piotr Bojanowski.
\newblock Vision transformers need registers.
\newblock In \emph{ICLR}, 2024.

\bibitem[Devlin et~al.(2019)Devlin, Chang, Lee, and Toutanova]{devlin2019bert}
Jacob Devlin, Ming-Wei Chang, Kenton Lee, and Kristina Toutanova.
\newblock Bert: Pre-training of deep bidirectional transformers for language understanding.
\newblock In \emph{NAACL-HLT}, pages 4171--4186, 2019.

\bibitem[Ding et~al.(2023{\natexlab{a}})Ding, Yang, Xue, Zhang, Bai, and Qi]{Ding_2023_CVPR}
Runyu Ding, Jihan Yang, Chuhui Xue, Wenqing Zhang, Song Bai, and Xiaojuan Qi.
\newblock Pla: Language-driven open-vocabulary 3d scene understanding.
\newblock In \emph{CVPR}, pages 7010--7019, 2023{\natexlab{a}}.

\bibitem[Ding et~al.(2023{\natexlab{b}})Ding, Yang, Xue, Zhang, Bai, and Qi]{ding2023pla}
Runyu Ding, Jihan Yang, Chuhui Xue, Wenqing Zhang, Song Bai, and Xiaojuan Qi.
\newblock {PLA}: Language-driven open-vocabulary {3D} scene understanding.
\newblock In \emph{CVPR}, pages 7010--7019, 2023{\natexlab{b}}.

\bibitem[Dosovitskiy et~al.(2021)Dosovitskiy, Beyer, Kolesnikov, Weissenborn, Zhai, Unterthiner, Dehghani, Minderer, Heigold, Gelly, Uszkoreit, and Houlsby]{dosovitskiy2021an}
Alexey Dosovitskiy, Lucas Beyer, Alexander Kolesnikov, Dirk Weissenborn, Xiaohua Zhai, Thomas Unterthiner, Mostafa Dehghani, Matthias Minderer, Georg Heigold, Sylvain Gelly, Jakob Uszkoreit, and Neil Houlsby.
\newblock An image is worth 16x16 words: Transformers for image recognition at scale.
\newblock In \emph{ICLR}, 2021.

\bibitem[Edstedt et~al.(2024)Edstedt, Sun, B{\"o}kman, Wadenb{\"a}ck, and Felsberg]{edstedt2024roma}
Johan Edstedt, Qiyu Sun, Georg B{\"o}kman, M{\aa}rten Wadenb{\"a}ck, and Michael Felsberg.
\newblock Roma: Robust dense feature matching.
\newblock In \emph{CVPR}, pages 19790--19800. IEEE, 2024.

\bibitem[El~Banani et~al.(2024)El~Banani, Raj, Maninis, Kar, Li, Rubinstein, Sun, Guibas, Johnson, and Jampani]{el2024probing}
Mohamed El~Banani, Amit Raj, Kevis-Kokitsi Maninis, Abhishek Kar, Yuanzhen Li, Michael Rubinstein, Deqing Sun, Leonidas Guibas, Justin Johnson, and Varun Jampani.
\newblock Probing the 3d awareness of visual foundation models.
\newblock In \emph{CVPR}, pages 21795--21806. IEEE, 2024.

\bibitem[Everingham et~al.(2015)Everingham, Eslami, Van~Gool, Williams, Winn, and Zisserman]{everingham2015pascal}
Mark Everingham, SM~Ali Eslami, Luc Van~Gool, Christopher~KI Williams, John Winn, and Andrew Zisserman.
\newblock The pascal visual object classes challenge: A retrospective.
\newblock \emph{International Journal of Computer Vision}, 111\penalty0 (1):\penalty0 98--136, 2015.

\bibitem[Frosst et~al.(2019)Frosst, Papernot, and Hinton]{frosst2019analyzing}
Nicholas Frosst, Nicolas Papernot, and Geoffrey Hinton.
\newblock Analyzing and improving representations with the soft nearest neighbor loss.
\newblock In \emph{ICML}, pages 2012--2020. PMLR, 2019.

\bibitem[Ghiasi et~al.(2022)Ghiasi, Gu, Cui, and Lin]{ghiasi2022openseg}
Golnaz Ghiasi, Xiuye Gu, Yin Cui, and Tsung-Yi Lin.
\newblock Scaling open-vocabulary image segmentation with image-level labels.
\newblock In \emph{ECCV}, pages 540--557. Springer, 2022.

\bibitem[Grill et~al.(2020)Grill, Strub, Altch{\'e}, Tallec, Richemond, Buchatskaya, Doersch, Avila~Pires, Guo, Gheshlaghi~Azar, et~al.]{grill2020bootstrap}
Jean-Bastien Grill, Florian Strub, Florent Altch{\'e}, Corentin Tallec, Pierre Richemond, Elena Buchatskaya, Carl Doersch, Bernardo Avila~Pires, Zhaohan Guo, Mohammad Gheshlaghi~Azar, et~al.
\newblock Bootstrap your own latent-a new approach to self-supervised learning.
\newblock \emph{NeurIPS}, 33:\penalty0 21271--21284, 2020.

\bibitem[Hajimiri et~al.(2025)Hajimiri, Ben~Ayed, and Dolz]{hajimiri2025pay}
Sina Hajimiri, Ismail Ben~Ayed, and Jose Dolz.
\newblock Pay attention to your neighbours: Training-free open-vocabulary semantic segmentation.
\newblock In \emph{WACV}, pages 5061--5071, 2025.

\bibitem[Hamilton et~al.(2022)Hamilton, Zhang, Hariharan, Snavely, and Freeman]{hamilton2022unsupervised}
Mark Hamilton, Zhoutong Zhang, Bharath Hariharan, Noah Snavely, and William~T. Freeman.
\newblock Unsupervised semantic segmentation by distilling feature correspondences.
\newblock In \emph{ICLR}, 2022.

\bibitem[He et~al.(2020)He, Fan, Wu, Xie, and Girshick]{he2020momentum}
Kaiming He, Haoqi Fan, Yuxin Wu, Saining Xie, and Ross Girshick.
\newblock Momentum contrast for unsupervised visual representation learning.
\newblock In \emph{CVPR}, pages 9726--9735. IEEE, 2020.

\bibitem[He et~al.(2022)He, Chen, Xie, Li, Doll{\'a}r, and Girshick]{he2022masked}
Kaiming He, Xinlei Chen, Saining Xie, Yanghao Li, Piotr Doll{\'a}r, and Ross Girshick.
\newblock Masked autoencoders are scalable vision learners.
\newblock In \emph{CVPR}, pages 15979--15988. IEEE, 2022.

\bibitem[Huh et~al.(2024)Huh, Cheung, Wang, and Isola]{huh2024platonic}
Minyoung Huh, Brian Cheung, Tongzhou Wang, and Phillip Isola.
\newblock Position: The platonic representation hypothesis.
\newblock In \emph{ICML}, 2024.

\bibitem[Jia et~al.(2021)Jia, Yang, Xia, Chen, Parekh, Pham, Le, Sung, Li, and Duerig]{jia2021scaling}
Chao Jia, Yinfei Yang, Ye Xia, Yi-Ting Chen, Zarana Parekh, Hieu Pham, Quoc Le, Yun-Hsuan Sung, Zhen Li, and Tom Duerig.
\newblock Scaling up visual and vision-language representation learning with noisy text supervision.
\newblock In \emph{ICML}, pages 4904--4916. PMLR, 2021.

\bibitem[Jiang et~al.(2024)Jiang, Shi, and Schiele]{Jiang_2024_CVPR}
Li Jiang, Shaoshuai Shi, and Bernt Schiele.
\newblock Open-vocabulary 3d semantic segmentation with foundation models.
\newblock In \emph{CVPR}, pages 21284--21294, 2024.

\bibitem[Jose et~al.(2025)Jose, Moutakanni, Kang, Baldassarre, Darcet, Xu, Li, Szafraniec, Ramamonjisoa, Oquab, et~al.]{jose2025dinov2}
Cijo Jose, Th{\'e}o Moutakanni, Dahyun Kang, Federico Baldassarre, Timoth{\'e}e Darcet, Hu Xu, Daniel Li, Marc Szafraniec, Micha{\"e}l Ramamonjisoa, Maxime Oquab, et~al.
\newblock Dinov2 meets text: A unified framework for image-and pixel-level vision-language alignment.
\newblock In \emph{CVPR}, pages 24905--24916. IEEE, 2025.

\bibitem[Khosla et~al.(2020)Khosla, Teterwak, Wang, Sarna, Tian, Isola, Maschinot, Liu, and Krishnan]{khosla2020supervised}
Prannay Khosla, Piotr Teterwak, Chen Wang, Aaron Sarna, Yonglong Tian, Phillip Isola, Aaron Maschinot, Ce Liu, and Dilip Krishnan.
\newblock Supervised contrastive learning.
\newblock \emph{NeurIPS}, 33:\penalty0 18661--18673, 2020.

\bibitem[Kim et~al.(2021)Kim, Son, and Kim]{kim2021vilt}
Wonjae Kim, Bokyung Son, and Ildoo Kim.
\newblock Vilt: Vision-and-language transformer without convolution or region supervision.
\newblock In \emph{ICML}, pages 5583--5594. PMLR, 2021.

\bibitem[Lan et~al.(2024{\natexlab{a}})Lan, Chen, Ke, Wang, Feng, and Zhang]{lan2024clearclip}
Mengcheng Lan, Chaofeng Chen, Yiping Ke, Xinjiang Wang, Litong Feng, and Wayne Zhang.
\newblock Clearclip: Decomposing clip representations for dense vision-language inference.
\newblock In \emph{ECCV}, pages 143--160. Springer, 2024{\natexlab{a}}.

\bibitem[Lan et~al.(2024{\natexlab{b}})Lan, Chen, Ke, Wang, Feng, and Zhang]{lan2024proxyclip}
Mengcheng Lan, Chaofeng Chen, Yiping Ke, Xinjiang Wang, Litong Feng, and Wayne Zhang.
\newblock Proxyclip: Proxy attention improves clip for open-vocabulary segmentation.
\newblock In \emph{ECCV}, pages 70--88. Springer, 2024{\natexlab{b}}.

\bibitem[Lee et~al.(2025)Lee, Park, Choe, Wang, Kautz, Cho, and Choy]{lee2025mosaic3d}
Junha Lee, Chunghyun Park, Jaesung Choe, Yu-Chiang~Frank Wang, Jan Kautz, Minsu Cho, and Chris Choy.
\newblock Mosaic3d: Foundation dataset and model for open-vocabulary 3d segmentation.
\newblock In \emph{CVPR}, pages 14089--14101, 2025.

\bibitem[Li et~al.(2022)Li, Weinberger, Belongie, Koltun, and Ranftl]{li2022lseg}
Boyi Li, Kilian~Q. Weinberger, Serge Belongie, Vladlen Koltun, and Ren{\'e} Ranftl.
\newblock Language-driven semantic segmentation.
\newblock In \emph{ICLR}, 2022.

\bibitem[Li et~al.(2025{\natexlab{a}})Li, Tu, Hui, Wang, Zhao, Xiao, Ren, Mei, Liu, Zheng, Zhou, and Xie]{li2025what}
Xianhang Li, Haoqin Tu, Mude Hui, Zeyu Wang, Bingchen Zhao, Junfei Xiao, Sucheng Ren, Jieru Mei, Qing Liu, Huangjie Zheng, Yuyin Zhou, and Cihang Xie.
\newblock What if we recaption billions of web images with {LL}a{MA}-3?
\newblock In \emph{ICML}, 2025{\natexlab{a}}.

\bibitem[Li et~al.(2025{\natexlab{b}})Li, Wang, Duan, Zhang, and Li]{li2025closer}
Yi Li, Hualiang Wang, Yiqun Duan, Jiheng Zhang, and Xiaomeng Li.
\newblock A closer look at the explainability of contrastive language-image pre-training.
\newblock \emph{PR}, 162:\penalty0 111409, 2025{\natexlab{b}}.

\bibitem[Lin et~al.(2014)Lin, Maire, Belongie, Hays, Perona, Ramanan, Doll{\'a}r, and Zitnick]{coco}
Tsung-Yi Lin, Michael Maire, Serge Belongie, James Hays, Pietro Perona, Deva Ramanan, Piotr Doll{\'a}r, and C.~Lawrence Zitnick.
\newblock Microsoft coco: Common objects in context.
\newblock In \emph{ECCV}, pages 740--755, Cham, 2014. Springer International Publishing.

\bibitem[Liu et~al.(2023)Liu, Ding, and Jiang]{liu2023gres}
Chang Liu, Henghui Ding, and Xudong Jiang.
\newblock Gres: Generalized referring expression segmentation.
\newblock In \emph{CVPR}, pages 23592--23601. IEEE, 2023.

\bibitem[Liu et~al.(2019)Liu, Ott, Goyal, Du, Joshi, Chen, Levy, Lewis, Zettlemoyer, and Stoyanov]{liu2019roberta}
Yinhan Liu, Myle Ott, Naman Goyal, Jingfei Du, Mandar Joshi, Danqi Chen, Omer Levy, Mike Lewis, Luke Zettlemoyer, and Veselin Stoyanov.
\newblock Roberta: A robustly optimized bert pretraining approach.
\newblock \emph{arXiv preprint arXiv:1907.11692}, 2019.

\bibitem[Maniparambil et~al.(2024)Maniparambil, Akshulakov, Djilali, El~Amine~Seddik, Narayan, Mangalam, and O'Connor]{maniparambil2024vision}
Mayug Maniparambil, Raiymbek Akshulakov, Yasser Abdelaziz~Dahou Djilali, Mohamed El~Amine~Seddik, Sanath Narayan, Karttikeya Mangalam, and Noel~E. O'Connor.
\newblock Do vision and language encoders represent the world similarly?
\newblock In \emph{CVPR}, pages 14334--14343, 2024.

\bibitem[Miech et~al.(2020)Miech, Alayrac, Smaira, Laptev, Sivic, and Zisserman]{miech2020end}
Antoine Miech, Jean-Baptiste Alayrac, Lucas Smaira, Ivan Laptev, Josef Sivic, and Andrew Zisserman.
\newblock End-to-end learning of visual representations from uncurated instructional videos.
\newblock In \emph{CVPR}, pages 9876--9886. IEEE, 2020.

\bibitem[Min et~al.(2019)Min, Lee, Ponce, and Cho]{min2019spair}
Juhong Min, Jongmin Lee, Jean Ponce, and Minsu Cho.
\newblock Spair-71k: A large-scale benchmark for semantic correspondence.
\newblock \emph{arXiv prepreint arXiv:1908.10543}, 2019.

\bibitem[Mottaghi et~al.(2014)Mottaghi, Chen, Liu, Cho, Lee, Fidler, Urtasun, and Yuille]{mottaghi2014role}
Roozbeh Mottaghi, Xianjie Chen, Xiaobai Liu, Nam-Gyu Cho, Seong-Whan Lee, Sanja Fidler, Raquel Urtasun, and Alan Yuille.
\newblock The role of context for object detection and semantic segmentation in the wild.
\newblock In \emph{CVPR}, pages 891--898, 2014.

\bibitem[Mukhoti et~al.(2023)Mukhoti, Lin, Poursaeed, Wang, Shah, Torr, and Lim]{mukhoti2023open}
Jishnu Mukhoti, Tsung-Yu Lin, Omid Poursaeed, Rui Wang, Ashish Shah, Philip~HS Torr, and Ser-Nam Lim.
\newblock Open vocabulary semantic segmentation with patch aligned contrastive learning.
\newblock In \emph{CVPR}, pages 19413--19423. IEEE, 2023.

\bibitem[Nathan~Silberman and Fergus(2012)]{Silberman:ECCV12}
Pushmeet~Kohli Nathan~Silberman, Derek~Hoiem and Rob Fergus.
\newblock Indoor segmentation and support inference from rgbd images.
\newblock In \emph{ECCV}, 2012.

\bibitem[Norelli et~al.(2023)Norelli, Fumero, Maiorca, Moschella, Rodol{\`a}, and Locatello]{norelli2023asif}
Antonio Norelli, Marco Fumero, Valentino Maiorca, Luca Moschella, Emanuele Rodol{\`a}, and Francesco Locatello.
\newblock {ASIF}: Coupled data turns unimodal models to multimodal without training.
\newblock In \emph{NeurIPS}, pages 15303--15319, 2023.

\bibitem[Oquab et~al.(2024)Oquab, Darcet, Moutakanni, Vo, Szafraniec, Khalidov, Fernandez, HAZIZA, Massa, El-Nouby, Assran, Ballas, Galuba, Howes, Huang, Li, Misra, Rabbat, Sharma, Synnaeve, Xu, Jegou, Mairal, Labatut, Joulin, and Bojanowski]{oquab2024dinov}
Maxime Oquab, Timoth{\'e}e Darcet, Th{\'e}o Moutakanni, Huy~V. Vo, Marc Szafraniec, Vasil Khalidov, Pierre Fernandez, Daniel HAZIZA, Francisco Massa, Alaaeldin El-Nouby, Mido Assran, Nicolas Ballas, Wojciech Galuba, Russell Howes, Po-Yao Huang, Shang-Wen Li, Ishan Misra, Michael Rabbat, Vasu Sharma, Gabriel Synnaeve, Hu Xu, Herve Jegou, Julien Mairal, Patrick Labatut, Armand Joulin, and Piotr Bojanowski.
\newblock {DINO}v2: Learning robust visual features without supervision.
\newblock \emph{TMLR}, 2024.
\newblock Featured Certification.

\bibitem[Park et~al.(2024)Park, Um, Yoon, Chun, and Yun]{park2024rococo}
Seulki Park, Daeho Um, Hajung Yoon, Sanghyuk Chun, and Sangdoo Yun.
\newblock Rococo: Robustness benchmark of ms-coco to stress-test image-text matching models.
\newblock In \emph{ECCV}, pages 71--91. Springer, 2024.

\bibitem[Paszke et~al.(2019)Paszke, Gross, Massa, Lerer, Bradbury, Chanan, Killeen, Lin, Gimelshein, Antiga, Desmaison, Kopf, Yang, DeVito, Raison, Tejani, Chilamkurthy, Steiner, Fang, Bai, and Chintala]{3454287.3455008}
Adam Paszke, Sam Gross, Francisco Massa, Adam Lerer, James Bradbury, Gregory Chanan, Trevor Killeen, Zeming Lin, Natalia Gimelshein, Luca Antiga, Alban Desmaison, Andreas Kopf, Edward Yang, Zachary DeVito, Martin Raison, Alykhan Tejani, Sasank Chilamkurthy, Benoit Steiner, Lu Fang, Junjie Bai, and Soumith Chintala.
\newblock Pytorch: An imperative style, high-performance deep learning library.
\newblock In \emph{Advances in Neural Information Processing Systems}. Curran Associates, Inc., 2019.

\bibitem[Peng et~al.(2023)Peng, Genova, Jiang, Tagliasacchi, Pollefeys, and Funkhouser]{peng2023openscene}
Songyou Peng, Kyle Genova, Chiyu~"Max" Jiang, Andrea Tagliasacchi, Marc Pollefeys, and Thomas Funkhouser.
\newblock Openscene: 3d scene understanding with open vocabularies.
\newblock In \emph{CVPR}, 2023.

\bibitem[Qiu et~al.(2025)Qiu, Wu, Ke, Bai, and Zhang]{qiu2025refining}
Congpei Qiu, Yanhao Wu, Wei Ke, Xiuxiu Bai, and Tong Zhang.
\newblock Refining clip's spatial awareness: A visual-centric perspective.
\newblock In \emph{ICLR}, pages 14450--14476, 2025.

\bibitem[Radford et~al.(2021)Radford, Kim, Hallacy, Ramesh, Goh, Agarwal, Sastry, Askell, Mishkin, Clark, et~al.]{radford2021learning}
Alec Radford, Jong~Wook Kim, Chris Hallacy, Aditya Ramesh, Gabriel Goh, Sandhini Agarwal, Girish Sastry, Amanda Askell, Pamela Mishkin, Jack Clark, et~al.
\newblock Learning transferable visual models from natural language supervision.
\newblock In \emph{ICML}, pages 8748--8763. PmLR, 2021.

\bibitem[Ranasinghe et~al.(2023)Ranasinghe, McKinzie, Ravi, Yang, Toshev, and Shlens]{ranasinghe2023perceptual}
Kanchana Ranasinghe, Brandon McKinzie, Sachin Ravi, Yinfei Yang, Alexander Toshev, and Jonathon Shlens.
\newblock Perceptual grouping in contrastive vision-language models.
\newblock In \emph{ICCV}, pages 5548--5561. IEEE, 2023.

\bibitem[Reimers and Gurevych(2019)]{reimers2019sentence}
Nils Reimers and Iryna Gurevych.
\newblock Sentence-bert: Sentence embeddings using siamese bert-networks.
\newblock In \emph{EMNLP}, pages 3982--3992, 2019.

\bibitem[Rozenberszki et~al.(2022)Rozenberszki, Litany, and Dai]{rozenberszki2022language}
David Rozenberszki, Or Litany, and Angela Dai.
\newblock Language-grounded indoor 3d semantic segmentation in the wild.
\newblock In \emph{ECCV}, pages 125--141. Springer, 2022.

\bibitem[Ruthardt et~al.(2026)Ruthardt, Gaur, Ramanan, Tapaswi, and Asano]{ruthardt2026steervit}
Jona Ruthardt, Manu Gaur, Deva Ramanan, Makarand Tapaswi, and Yuki~M. Asano.
\newblock Steerable visual representations.
\newblock In \emph{ECCV}, 2026.

\bibitem[Salakhutdinov and Hinton(2007)]{pmlr-v2-salakhutdinov07a}
Ruslan Salakhutdinov and Geoff Hinton.
\newblock Learning a nonlinear embedding by preserving class neighbourhood structure.
\newblock In \emph{AISTATS}, pages 412--419, San Juan, Puerto Rico, 2007. PMLR.

\bibitem[Schuhmann et~al.(2022)Schuhmann, Beaumont, Vencu, Gordon, Wightman, Cherti, Coombes, Katta, Mullis, Wortsman, et~al.]{schuhmann2022laion}
Christoph Schuhmann, Romain Beaumont, Richard Vencu, Cade Gordon, Ross Wightman, Mehdi Cherti, Theo Coombes, Aarush Katta, Clayton Mullis, Mitchell Wortsman, et~al.
\newblock Laion-5b: An open large-scale dataset for training next generation image-text models.
\newblock \emph{NeurIPS}, 35:\penalty0 25278--25294, 2022.

\bibitem[Sennrich et~al.(2016)Sennrich, Haddow, and Birch]{sennrich2016neural}
Rico Sennrich, Barry Haddow, and Alexandra Birch.
\newblock Neural machine translation of rare words with subword units.
\newblock In \emph{ACL}, pages 1715--1725, 2016.

\bibitem[Sharma et~al.(2018)Sharma, Ding, Goodman, and Soricut]{sharma2018conceptual}
Piyush Sharma, Nan Ding, Sebastian Goodman, and Radu Soricut.
\newblock Conceptual captions: A cleaned, hypernymed, image alt-text dataset for automatic image captioning.
\newblock In \emph{ACL}, pages 2556--2565, 2018.

\bibitem[Siméoni et~al.(2026)Siméoni, Vo, Seitzer, Baldassarre, Oquab, Jose, Khalidov, Szafraniec, Yi, Ramamonjisoa, Massa, Haziza, Wehrstedt, Wang, Darcet, Moutakanni, Sentana, Roberts, Vedaldi, Tolan, Brandt, Couprie, Mairal, Jégou, Labatut, and Bojanowski]{siméoni2025dinov3}
Oriane Siméoni, Huy~V. Vo, Maximilian Seitzer, Federico Baldassarre, Maxime Oquab, Cijo Jose, Vasil Khalidov, Marc Szafraniec, Seungeun Yi, Michaël Ramamonjisoa, Francisco Massa, Daniel Haziza, Luca Wehrstedt, Jianyuan Wang, Timothée Darcet, Théo Moutakanni, Leonel Sentana, Claire Roberts, Andrea Vedaldi, Jamie Tolan, John Brandt, Camille Couprie, Julien Mairal, Hervé Jégou, Patrick Labatut, and Piotr Bojanowski.
\newblock Dinov3.
\newblock \emph{TMLR}, 2026.

\bibitem[Straub et~al.(2019)Straub, Whelan, Ma, Chen, Wijmans, Green, Engel, Mur-Artal, Ren, Verma, et~al.]{straub2019replica}
Julian Straub, Thomas Whelan, Lingni Ma, Yufan Chen, Erik Wijmans, Simon Green, Jakob~J Engel, Raul Mur-Artal, Carl Ren, Shobhit Verma, et~al.
\newblock The replica dataset: A digital replica of indoor spaces.
\newblock \emph{arXiv preprint arXiv:1906.05797}, 2019.

\bibitem[Thomee et~al.(2016)Thomee, Shamma, Friedland, Elizalde, Ni, Poland, Borth, and Li]{thomee2016yfcc100m}
Bart Thomee, David~A Shamma, Gerald Friedland, Benjamin Elizalde, Karl Ni, Douglas Poland, Damian Borth, and Li-Jia Li.
\newblock Yfcc100m: The new data in multimedia research.
\newblock \emph{Communications of the ACM}, 59\penalty0 (2):\penalty0 64--73, 2016.

\bibitem[Tschannen et~al.(2025)Tschannen, Gritsenko, Wang, Naeem, Alabdulmohsin, Parthasarathy, Evans, Beyer, Xia, Mustafa, et~al.]{tschannen2025siglip}
Michael Tschannen, Alexey Gritsenko, Xiao Wang, Muhammad~Ferjad Naeem, Ibrahim Alabdulmohsin, Nikhil Parthasarathy, Talfan Evans, Lucas Beyer, Ye Xia, Basil Mustafa, et~al.
\newblock Siglip 2: Multilingual vision-language encoders with improved semantic understanding, localization, and dense features.
\newblock \emph{arXiv preprint arXiv:2502.14786}, 2025.

\bibitem[Vaswani et~al.(2017)Vaswani, Shazeer, Parmar, Uszkoreit, Jones, Gomez, Kaiser, and Polosukhin]{vaswani2017attention}
Ashish Vaswani, Noam Shazeer, Niki Parmar, Jakob Uszkoreit, Llion Jones, Aidan~N Gomez, {\L}ukasz Kaiser, and Illia Polosukhin.
\newblock Attention is all you need.
\newblock \emph{NeurIPS}, 30, 2017.

\bibitem[Wang et~al.(2024)Wang, Mei, and Yuille]{wang2024sclip}
Feng Wang, Jieru Mei, and Alan Yuille.
\newblock Sclip: Rethinking self-attention for dense vision-language inference.
\newblock In \emph{ECCV}, pages 315--332. Springer, 2024.

\bibitem[Wu et~al.(2024)Wu, Jiang, Wang, Liu, Liu, Qiao, Ouyang, He, and Zhao]{wu2024ptv3}
Xiaoyang Wu, Li Jiang, Peng-Shuai Wang, Zhijian Liu, Xihui Liu, Yu Qiao, Wanli Ouyang, Tong He, and Hengshuang Zhao.
\newblock Point transformer v3: Simpler, faster, stronger.
\newblock In \emph{CVPR}, 2024.

\bibitem[Wu et~al.(2025)Wu, DeTone, Frost, Shen, Xie, Yang, Engel, Newcombe, Zhao, and Straub]{wu2025sonata}
Xiaoyang Wu, Daniel DeTone, Duncan Frost, Tianwei Shen, Chris Xie, Nan Yang, Jakob Engel, Richard Newcombe, Hengshuang Zhao, and Julian Straub.
\newblock Sonata: Self-supervised learning of reliable point representations.
\newblock In \emph{CVPR}, 2025.

\bibitem[Xu et~al.(2023)Xu, Zhang, Wei, Hu, and Bai]{xu2023san}
Mengde Xu, Zheng Zhang, Fangyun Wei, Han Hu, and Xiang Bai.
\newblock Side adapter network for open-vocabulary semantic segmentation.
\newblock In \emph{CVPR}, pages 2945--2954, 2023.

\bibitem[Yang et~al.(2024{\natexlab{a}})Yang, Ding, Deng, Wang, and Qi]{yang2024regionplc}
Jihan Yang, Runyu Ding, Weipeng Deng, Zhe Wang, and Xiaojuan Qi.
\newblock Regionplc: Regional point-language contrastive learning for open-world 3d scene understanding.
\newblock In \emph{CVPR}, 2024{\natexlab{a}}.

\bibitem[Yang et~al.(2024{\natexlab{b}})Yang, Kang, Huang, Xu, Feng, and Zhao]{yang2024depth}
Lihe Yang, Bingyi Kang, Zilong Huang, Xiaogang Xu, Jiashi Feng, and Hengshuang Zhao.
\newblock Depth anything: Unleashing the power of large-scale unlabeled data.
\newblock In \emph{CVPR}, pages 10371--10381. IEEE, 2024{\natexlab{b}}.

\bibitem[Yang et~al.(2022)Yang, Wang, Tang, Chen, Zhao, and Torr]{yang2022lavt}
Zhao Yang, Jiaqi Wang, Yansong Tang, Kai Chen, Hengshuang Zhao, and Philip H.~S. Torr.
\newblock {LAVT}: Language-aware vision transformer for referring image segmentation.
\newblock In \emph{CVPR}, pages 18155--18165, 2022.

\bibitem[Yeshwanth et~al.(2023)Yeshwanth, Liu, Nie{\ss}ner, and Dai]{yeshwanth2023scannet++}
Chandan Yeshwanth, Yueh-Cheng Liu, Matthias Nie{\ss}ner, and Angela Dai.
\newblock Scannet++: A high-fidelity dataset of 3d indoor scenes.
\newblock In \emph{ICCV}, pages 12--22. IEEE, 2023.

\bibitem[Yilmaz et~al.(2026)Yilmaz, Kruse, H{\"o}fer, de~Geus, and Leibe]{yilmaz2026volt}
Kadir Yilmaz, Adrian Kruse, Tristan H{\"o}fer, Daan de Geus, and Bastian Leibe.
\newblock {Volume Transformer: Revisiting Vanilla Transformers for 3D Scene Understanding}.
\newblock In \emph{ECCV}, 2026.

\bibitem[Yoon et~al.(2026)Yoon, Kwon, Oh, and Yoon]{yoon2026dinode}
Sung-Hoon Yoon, Hoyong Kwon, Changgyoon Oh, and Kuk-Jin Yoon.
\newblock Dinode: Continuous vision-text alignment for open-vocabulary semantic segmentation.
\newblock In \emph{ECCV}, pages 258--277. Springer, 2026.

\bibitem[Yu et~al.(2016)Yu, Poirson, Yang, Berg, and Berg]{yu2016refcoco}
Licheng Yu, Patrick Poirson, Shan Yang, Alexander~C. Berg, and Tamara~L. Berg.
\newblock Modeling context in referring expressions.
\newblock In \emph{ECCV}, pages 69--85. Springer, 2016.

\bibitem[Yuksekgonul et~al.(2023)Yuksekgonul, Bianchi, Kalluri, Jurafsky, and Zou]{yuksekgonul2023when}
Mert Yuksekgonul, Federico Bianchi, Pratyusha Kalluri, Dan Jurafsky, and James Zou.
\newblock When and why vision-language models behave like bags-of-words, and what to do about it?
\newblock In \emph{ICLR}, 2023.

\bibitem[Zhai et~al.(2022)Zhai, Wang, Mustafa, Steiner, Keysers, Kolesnikov, and Beyer]{zhai2022lit}
Xiaohua Zhai, Xiao Wang, Basil Mustafa, Andreas Steiner, Daniel Keysers, Alexander Kolesnikov, and Lucas Beyer.
\newblock Lit: Zero-shot transfer with locked-image text tuning.
\newblock In \emph{CVPR}, pages 18102--18112. IEEE, 2022.

\bibitem[Zhai et~al.(2023)Zhai, Mustafa, Kolesnikov, and Beyer]{zhai2023sigmoid}
Xiaohua Zhai, Basil Mustafa, Alexander Kolesnikov, and Lucas Beyer.
\newblock Sigmoid loss for language image pre-training.
\newblock In \emph{ICCV}, pages 11941--11952. IEEE, 2023.

\bibitem[Zhang et~al.(2025{\natexlab{a}})Zhang, Yang, and Agrawal]{zhang2025sail}
Le Zhang, Qian Yang, and Aishwarya Agrawal.
\newblock Assessing and learning alignment of unimodal vision and language models.
\newblock In \emph{CVPR}, pages 14604--14614, 2025{\natexlab{a}}.

\bibitem[Zhang et~al.(2023)Zhang, Gong, and Chang]{zhang2023multi3drefer}
Yiming Zhang, ZeMing Gong, and Angel~X Chang.
\newblock Multi3drefer: Grounding text description to multiple 3d objects.
\newblock In \emph{ICCV}, pages 15225--15236, 2023.

\bibitem[Zhang et~al.(2025{\natexlab{b}})Zhang, Li, Long, Zhang, Lin, Yang, Xie, Yang, Liu, Lin, et~al.]{zhang2025qwen3}
Yanzhao Zhang, Mingxin Li, Dingkun Long, Xin Zhang, Huan Lin, Baosong Yang, Pengjun Xie, An Yang, Dayiheng Liu, Junyang Lin, et~al.
\newblock Qwen3 embedding: Advancing text embedding and reranking through foundation models.
\newblock \emph{arXiv preprint arXiv:2506.05176}, 2025{\natexlab{b}}.

\bibitem[Zhang et~al.(2025{\natexlab{c}})Zhang, Wu, Lao, Wang, Tian, Wang, and Zhao]{zhang2025concerto}
Yujia Zhang, Xiaoyang Wu, Yixing Lao, Chengyao Wang, Zhuotao Tian, Naiyan Wang, and Hengshuang Zhao.
\newblock Concerto: Joint 2d-3d self-supervised learning emerges spatial representations.
\newblock In \emph{NeurIPS}, 2025{\natexlab{c}}.

\bibitem[Zhong et~al.(2022)Zhong, Yang, Zhang, Li, Codella, Li, Zhou, Dai, Yuan, Li, and Gao]{zhong2022regionclip}
Yiwu Zhong, Jianwei Yang, Pengchuan Zhang, Chunyuan Li, Noel Codella, Liunian~Harold Li, Luowei Zhou, Xiyang Dai, Lu Yuan, Yin Li, and Jianfeng Gao.
\newblock {RegionCLIP}: Region-based language-image pretraining.
\newblock In \emph{CVPR}, pages 16793--16803, 2022.

\bibitem[Zhou et~al.(2017)Zhou, Zhao, Puig, Fidler, Barriuso, and Torralba]{zhou2017scene}
Bolei Zhou, Hang Zhao, Xavier Puig, Sanja Fidler, Adela Barriuso, and Antonio Torralba.
\newblock Scene parsing through ade20k dataset.
\newblock In \emph{CVPR}, pages 5122--5130. IEEE, 2017.

\bibitem[Zhou et~al.(2019)Zhou, Zhao, Puig, Xiao, Fidler, Barriuso, and Torralba]{zhou2019semantic}
Bolei Zhou, Hang Zhao, Xavier Puig, Tete Xiao, Sanja Fidler, Adela Barriuso, and Antonio Torralba.
\newblock Semantic understanding of scenes through the ade20k dataset.
\newblock \emph{International Journal of Computer Vision}, 127\penalty0 (3):\penalty0 302--321, 2019.

\bibitem[Zhou et~al.(2022{\natexlab{a}})Zhou, Loy, and Dai]{zhou2022extract}
Chong Zhou, Chen~Change Loy, and Bo Dai.
\newblock Extract free dense labels from clip.
\newblock In \emph{ECCV}, pages 696--712. Springer, 2022{\natexlab{a}}.

\bibitem[Zhou et~al.(2022{\natexlab{b}})Zhou, Wei, Wang, Shen, Xie, Yuille, and Kong]{zhou2022image}
Jinghao Zhou, Chen Wei, Huiyu Wang, Wei Shen, Cihang Xie, Alan Yuille, and Tao Kong.
\newblock Image {BERT} pre-training with online tokenizer.
\newblock In \emph{ICLR}, 2022{\natexlab{b}}.

\bibitem[Zhu et~al.(2026)Zhu, Jin, Liao, Xiao, Zhu, Yu, and Dai]{zhu2026vip}
Hao Zhu, Shuo Jin, Wenbin Liao, Jiayu Xiao, Yan Zhu, Siyue Yu, and Feng Dai.
\newblock {VIP}: Visual-guided prompt evolution for efficient dense vision-language inference.
\newblock In \emph{ICML}, 2026.

\end{thebibliography}
}

\clearpage
\setcounter{page}{1}
\maketitlesupplementary
\appendix
\crefalias{section}{appendix}
\crefalias{subsection}{appendix}
\crefalias{subsubsection}{appendix}
\counterwithin{figure}{section}
\counterwithin{table}{section}

We instantiate \method in three settings, namely images with text (\Cref{app:impl:2d}), 3D scenes with text (\Cref{app:impl:3d}), and 3D scenes with images (\Cref{app:impl:3dimg}). In each section, we describe the hyperparameters, training strategy, training data, and description of baselines and their implementation details. In \Cref{app:ablations}, we present additional results and ablation studies for \method. Finally, in \Cref{app:qualitative}, we show qualitative results of \method in all three settings. We organize all our notations in \Cref{tab:notation}.

\section{Implementation Details for OVS of Images}
\label{app:impl:2d}
\begin{table*}[t]
  \centering
  \footnotesize
  \begin{tabular}{@{}l p{0.74\textwidth}@{}}
    \toprule
    \textbf{Symbol} & \textbf{Meaning} \\
    \midrule
    \multicolumn{2}{@{}l}{\emph{Modalities, encoders and tokens (Section~\ref{sec:problem})}} \\
    $A$, $B$ & The two modalities. $A$ is spatial (image or 3D point cloud), and $B$ is the query modality (text or image). \\
    $a \in A$, $b \in B$ & One input of each modality. \\
    $\Phi_A$, $\Phi_B$ & Frozen, separately pretrained encoders of $A$ and $B$. \\
    $\rmX_a \in \sR^{L_A \times d_A}$ & Token features $\Phi_A(a)$ of $a$. \\
    $\rmX_b \in \sR^{L_B \times d_B}$ & Token features $\Phi_B(b)$ of $b$. \\
    $L_A$, $L_B$ & Number of tokens of $a$ and of $b$. \\
    $d_A$, $d_B$ & Feature dimensions of $\Phi_A$ and $\Phi_B$. \\
    $i$, $j$ & Token indices, with $i \in \{1,\dots,L_A\}$ and $j \in \{1,\dots,L_B\}$. \\
    $\rvx_a^i$, $\rvy_b^j$ & The $i$-th token of $\mathbf{X}_a$ and the $j$-th token of $\mathbf{Y}_b$. \\
    $T$ & Dense alignment function, $\mathbf{Z}_a = T(\mathbf{X}_a, \mathbf{Y}_b)$. \\
    $\mathbf{Z}_a \in \mathbb{R}^{L_A \times d}$ & Densely aligned tokens of $a$, with tokens $\mathbf{z}_a^i \in \mathbb{R}^{d}$. \\
    $d$ & Dimension of the shared token space. \\
    \midrule
    \multicolumn{2}{@{}l}{\emph{Training data (\Cref{sec:training})}} \\
    $R$ & Number of inputs of $B$ that come with one input $a$, with $R \ge 2$. \\
    $r$, $s$ & Indices over the inputs of $B$ of one sample. \\
    $b_r$ & The $r$-th input of $B$ for $a$. It describes a spatial region of $a$ or nothing. \\
    $\rvo_r \in [0,1]^{L_A}$ & Soft segmentation map of $b_r$ in $a$. $\mathbf{o}_r = \mathbf{0}$ if $b_r$ describes nothing in $a$. \\
    $o_r^i$ & Fraction of the pixels (or points) of token $\mathbf{x}_a^i$ inside the region that $b_r$ describes. \\
    $\mathcal{C}_r$ & Set of classes of the objects that $b_r$ describes. \\
    $n$ & Number of samples $a_p$ in a training batch. \\
    $m$ & Number of inputs of $B$ sampled for each $a_p$. \\
    $p$, $q$ & Indices over the samples of a batch. \\
    $a_p$, $b_{pr}$, $\rvo_{pr}$, $\mathcal{C}_{pr}$ & The quantities above for sample $p$ and input $r$ of a batch. \\
    \midrule
    \multicolumn{2}{@{}l}{\emph{Shared token space (\Cref{sec:dense})}} \\
    $\rmW_A$, $\rmW_B$ & Weights of the linear projections of the two modalities. \\
    $\tilde{\rmX}_a \in \mathbb{R}^{L_A \times d}$ & Tokens of $a$ in the shared token space, $\rmX_a \rmW_A^\top$. \\
    $\tilde{\rmY}_b \in \mathbb{R}^{L_B \times d}$ & Tokens of $b$ in the shared token space, $\rmY_b \mathbf{W}_B^\top$. \\
    $\rvx_{pr}$ & Region feature. The average of the tokens of $\tilde{\rmX}_{a_p}$ weighted by $\rvo_{pr}$, $\ell_2$-normalized. \\
    $\rvy_{pr}$ & Feature of $b_{pr}$. The last token of $\tilde{\rmY}_{b_{pr}}$, $\ell_2$-normalized. \\
    $\mathcal{P}_{pr}$, $\mathcal{N}_{pr}$ & Sets of positive and negative candidates of the anchor $\mathbf{x}_{pr}$. \\
    $\mathcal{A}_{\mathbf{x}}$, $\mathcal{A}_{\mathbf{y}}$ & Sets of anchors with a non-empty map, $\mathbf{o}_{pr} \neq \mathbf{0}$. \\
    $\tau$ & Temperature of the contrastive loss. \\
    $\mathbf{X}'_a$, $\tilde{\mathbf{X}}'_a$ & $\mathbf{X}_a$ and $\tilde{\mathbf{X}}_a$ with every token $\ell_2$-normalized. \\
    \midrule
    \multicolumn{2}{@{}l}{\emph{Steering transformer and heads (\Cref{sec:steer} and~\ref{sec:training})}} \\
    $F$ & Steering transformer, an encoder-only transformer. \\
    $\mathbf{P} \in \mathbb{R}^{L_A \times d}$ & Sinusoidal positional encodings of the tokens of $a$. \\
    $\mathbf{P}_B \in \mathbb{R}^{L_B \times d}$ & Positional encodings of the tokens of $b$, used when $B$ is spatial. \\
    $\boldsymbol{\rho}_A$, $\boldsymbol{\rho}_B \in \mathbb{R}^{1 \times d}$ & Learnable modality tokens. \\
    $\mathbf{z}_{\rho_A}$, $\mathbf{z}_{\rho_B}$ & Outputs of $F$ at the modality tokens. They are discarded. \\
    $\mathbf{Z}_{b_r}$, $\mathbf{z}_{b_r}$ & Outputs of $F$ at the tokens of $b_r$, and the last of them. \\
    $h_{\mathrm{pres}}$, $h_{\mathrm{ovl}}$ & MLP heads for presence and overlap. \\
    $\hat{\pi}_r$ & Presence logit of $b_r$ in $a$, $h_{\mathrm{pres}}(\mathbf{Z}_a, \mathbf{z}_{b_r})$. \\
    $\hat{\omega}_r^i$ & Overlap logit of token $i$ for $b_r$, $h_{\mathrm{ovl}}(\mathbf{z}_a^i, \mathbf{z}_{b_r})$. \\
    $\hat{o}_r^i$ & Predicted soft segmentation, $\sigma(\hat{\pi}_r)\,\sigma(\hat{\omega}_r^i)$. \\
    $\sigma(\cdot)$ & Logistic function. \\
    $g_{pr}$ & Presence label. It is 1 if $\mathbf{o}_{pr} \neq \mathbf{0}$ and 0 otherwise. \\
    \midrule
    \multicolumn{2}{@{}l}{\emph{Losses (\Cref{sec:dense} and~\ref{sec:training})}} \\
    $\ell_{\mathrm{NCE}}$, $\mathcal{L}_{\mathrm{align}}$ & Supervised contrastive loss of one anchor, and the alignment loss. \\
    $\mathcal{L}_{\mathrm{gram}}$ & Gram anchoring loss on the tokens of $A$. \\
    $\mathcal{L}_{\mathrm{cls}}$ & Presence classification loss (binary cross-entropy). \\
    $\ell_{\mathrm{rank}}$, $\mathcal{L}_{\mathrm{rank}}$ & Presence ranking loss of one sample, and its batch average. \\
    $\mathcal{L}_{\mathrm{ovl}}$ & Overlap loss on the samples with $g_{pr} = 1$. \\
    $\mathcal{L}_{\mathrm{total}}$, $\lambda_{\bullet}$ & Total loss, and the scalar weights of its terms. \\
    $\delta$ & IoU threshold above which two frames of a scan count as positives (image queries in 3D). \\
    \bottomrule
  \end{tabular}
  \caption{\textbf{Notation.} Symbols of \Cref{sec:problem} and \Cref{sec:method} in the order of their first use.}
  \label{tab:notation}
\end{table*}

\begin{table}[t]
\centering
\footnotesize
\setlength{\tabcolsep}{4pt}
\renewcommand{\arraystretch}{1.2}
\newcommand{\group}[1]{\addlinespace[3pt]\multicolumn{2}{@{}l}{\textbf{#1}}\\\addlinespace[1pt]}
\caption{\textbf{Implementation details} of \textsc{DeAl} for images with text. Where several encoders are used, the encoder a value belongs to is given in parentheses.}
\label{tab:impl-image-text}
\begin{tabularx}{\columnwidth}{@{}l>{\raggedright\arraybackslash}X@{}}
\toprule
\group{Frozen encoders and inputs}
\quad $\Phi_A$ & DINOv3 ViT-L/16 \newline DINOv2 ViT-L/14 \\
\quad $\Phi_B$ & CLIP ViT-L/14 text \newline Qwen3-Embedding-8B \newline RoBERTa-L \\
\quad Input $a$ & $512^2$ pixels (DINOv3) \newline $518^2$ pixels (DINOv2) \\
\quad Tokens of $a$ & $32^2$ patches (DINOv3) \newline $37^2$ patches (DINOv2) \\
\quad Token representing $b$ & last (CLIP, Qwen) \newline mean (RoBERTa) \\
\quad Positional encoding $\rmP$ & 2D sinusoidal \\
\group{Architecture of $F$}
\quad Width $d$ & 768 \\
\quad Layers & 4 \\
\quad Heads & 6 \\
\quad MLP ratio & 4 \\
\quad Dropout & 0.1 \\
\quad Trainable parameters & 36.2M (CLIP) \newline 38.8M (Qwen) \newline 36.4M (RoBERTa) \\
\group{Training data}
\quad Training set & gRefCOCO train (16{,}994 images) \newline SA-Co/Gold (14{,}065 images) \\
\quad Validation set & gRefCOCO val (1{,}501 images) \\
\quad Inputs $b_r$ per $a$ & gRefCOCO: 2 + 2 expressions, 1 + 1 classes \newline SA-Co/Gold: 2 + 2 phrases \\
\group{First stage}
\quad Epochs & 50 \\
\quad Peak learning rate & $2 \times 10^{-4}$ \\
\quad Start of second stage & last epoch \\
\group{Second stage}
\quad Epochs & 75 \\
\quad Peak learning rate & $1 \times 10^{-4}$ \\
\group{Optimization (both stages)}
\quad Batch size $n$ & 128 images (DINOv3) \newline 64 images (DINOv2) \\
\quad Optimizer & AdamW, weight decay 0.01, gradient clipping at norm 1 \\
\quad Schedule & linear warmup over 200 steps, cosine decay to $5\%$ of the peak \\
\quad Temperature $\tau$ & 0.07 \\
\quad Loss weights & $\lambda_{\mathrm{align}} = 0.1$ (first stage: 1), $\lambda_{\mathrm{gram}} = 0.1$, $\lambda_{\mathrm{cls}} = 1$, $\lambda_{\mathrm{rank}} = 0.1$, $\lambda_{\mathrm{ovl}} = 1$ \\
\group{Compute}
\quad Hardware & 1 NVIDIA H200 GPU \\
\quad Training time & 5\,h 13\,min \\
\bottomrule
\end{tabularx}
\end{table}

\begin{table}[t]
\centering
\scriptsize
\setlength{\tabcolsep}{2.7pt}
\begin{tabularx}{\linewidth}{@{}l >{\raggedright\arraybackslash}X >{\raggedright\arraybackslash}X@{}}
\toprule
Label & Condition on $(\rvx_{pr}, \rvy_{qs})$ & Explanation \\
\midrule
\ding{51} & $\rvo_{qs} \neq \vzero$, $q = p$, $\rvo_{qs} = \rvo_{pr}$ & $b_{qs}$ and $b_{pr}$ describe the same region of $a_p$ \\
\ding{51} & $\rvo_{qs} \neq \vzero$, $b_{qs} = b_{pr}$ & the same input $b$ appears in both $a_p$ and $a_q$\\
\ding{55} & $\rvo_{qs} \neq \vzero$, $\mathcal{C}_{qs} \cap \mathcal{C}_{pr} = \emptyset$ & $b_{qs}$ and $b_{pr}$ describe objects of different classes \\
\ding{55} & $\exists\, t \in [m]$, $b_{qs} = b_{pt}$, $\rvo_{pt} = \vzero$ & $b_{qs}$ is absent from $a_p$ \\
\bottomrule
\end{tabularx}
\caption{Labels of a pair $(\rvx_{pr}, \rvy_{qs})$. The first row that applies decides the label, and a pair that matches no row is unlabeled.}
\label{tab:labels}
\vspace{-0.1in}
\end{table}
\paragraph{Common setup.}
$\Phi_A$ and $\Phi_B$ stay frozen in all settings.
We compute their token features once and train \textsc{DeAl} on the stored features.
$\mathrm{Proj}$ applies a LayerNorm before $\rmW$ and a second LayerNorm after it.
$h_{\mathrm{pres}}$ and $h_{\mathrm{ovl}}$ share the form $\mathrm{MLP}(\rvv) = \rmW_2\, \mathrm{GELU}\big(\rmW_1 \mathrm{LN}(\rvv)\big)$, where $\rmW_1$ maps to width $d$ and $\rmW_2$ maps to one logit.
We pool $\rmZ_a$ with multi-head attention that uses $\rvz_b$ as the query, $\rvu = \mathrm{MHA}(\rvz_b, \rmZ_a, \rmZ_a)$, and compute
\begin{align}
h_{\mathrm{pres}}(\rmZ_a, \rvz_b) &= \mathrm{MLP}_{\mathrm{pres}}\big([\rvu;\, \rvz_b;\, \rvu \odot \rvz_b;\, |\rvu - \rvz_b|]\big), \\
h_{\mathrm{ovl}}(\rvz^i_a, \rvz_b) &= \mathrm{MLP}_{\mathrm{ovl}}\big([\rvz^i_a;\, \rvz_b;\, \rvz^i_a \odot \rvz_b]\big).
\end{align}
In the first stage, we train $\rmW_A$ and $\rmW_B$ with $\mathcal{L}_{\mathrm{align}} + \lambda_{\mathrm{gram}}\mathcal{L}_{\mathrm{gram}}$.
In the second stage, we train all components with $\mathcal{L}_{\mathrm{total}}$ (\cref{eqn:total_loss}).
To limit memory, we compute $\ell_{\mathrm{gram}}$ (\cref{eqn:gram}) on 64 of the $L_A$ tokens of $a$, which replaces $L_A$ by 64 in \cref{eqn:gram}.
We take the tokens $\rvx^i_a$ with $i = 1 + \mathrm{round}\big(k\,(L_A - 1)/63\big)$ for $k = 0, \dots, 63$.
For an image with $32 \times 32$ tokens, these are about two tokens per row of the token grid.
We use AdamW without weight decay on biases and normalization parameters.
The learning rate increases linearly over $\min(200, 0.2\,T)$ steps, where $T$ is the number of steps of the stage.
It then decays with a cosine schedule to $5\%$ of its peak.
We clip gradients to norm $1$ and train in bfloat16 mixed precision.
After each epoch of the second stage, we compare the overlaps $\sigma(\hat{\omega}^i_r)$ with $o^i_r$ on a validation set, over all $b_r$ with $\rvo_r \neq \mathbf{0}$. No validation set overlaps an evaluation benchmark.
We train each model on one NVIDIA H200 GPU, using PyTorch framework~\citep{3454287.3455008}.

\paragraph{Encoders and Training Samples.}
$\Phi_A$ is the ViT-L variant of DINOv2~\cite{oquab2024dinov} or DINOv3~\cite{siméoni2025dinov3}, both trained by self-distillation on images alone.
$\Phi_B$ is one of three text encoders that differ in architecture and pretraining.
RoBERTa-Large~\cite{liu2019roberta} is a bidirectional encoder pretrained with masked language modeling on text alone.
Qwen3-Embedding-8B~\cite{zhang2025qwen3} is a decoder-only language model with causal attention.
It is pretrained autoregressively and then fine-tuned with a contrastive objective for text embedding, also without images.
The CLIP ViT-L/14 text encoder~\cite{radford2021learning} is a causally masked transformer trained jointly with an image encoder through an image--text contrastive objective.
It is therefore the only one of the three that is already aligned with images. 
For DINOv3 ViT-L/16, we resize each image to $512 \times 512$ pixels with bicubic interpolation, which yields $32 \times 32$ tokens.
For DINOv2 ViT-L/14, we resize each image to $518 \times 518$ pixels, which yields $37 \times 37$ tokens.
We apply no data augmentation.
For RoBERTa-L we replace the last token in \cref{eqn:pool} and in $\rvz_{b_r}$ by the mean over all tokens of $b$ following Sentence-BERT~\cite{reimers2019sentence}.
We train on 16{,}994 images of gRefCOCO~\citep{liu2023gres} train and 14{,}065 images of SA-Co/Gold~\citep{carion2026sam}.
We hold out the remaining $10\%$ of SA-Co/Gold images (1{,}563 images) for validation.
Each epoch draws 31{,}059 images, half from each dataset.
For a gRefCOCO image, the $R$ inputs are its distinct expressions and the 80 COCO classes in the form ``every \{class\}''.
From these we sample up to $m = 6$ inputs $b_r$.
Two are expressions that describe objects in $a$, and two are expressions that describe nothing in $a$.
The other two are a present and an absent COCO class.
A class is absent only if the complete COCO instance annotations contain no instance of it in the image.
We sample expressions that describe different objects before several expressions of the same objects.
For an expression, we take the union of the masks of the objects that $b_r$ describes, and $\mathcal{C}_r$ contains the COCO classes of these objects.
For a class, we take the union of the masks of all its instances, and $\mathcal{C}_r$ contains this class.
$o^i_r$ is the fraction of the pixels of token $\rvx^i_a$ inside this union, which we compute at the original image resolution.
For a SA-Co/Gold image, the $R$ inputs are its noun phrases, and we sample up to two present and two absent noun phrases.
We use only the phrases on which all three annotators agree whether the phrase is present in $a$.
For a present phrase, we take the union of all masks of one annotator and compute $o^i_r$ as above.
SA-Co/Gold has no fixed set of classes, so we set $\mathcal{C}_r = \emptyset$.
The third row of Table~\ref{tab:labels} applies only if both class sets are non-empty.
If an image has fewer inputs of one kind than we sample, we use all of them.

\subsection{Datasets}
\label{app:impl:2d:datasets}

\paragraph{Training data for images with text.}
gRefCOCO~\cite{liu2023gres} is a dataset for generalized referring expression segmentation.
In this task, a model receives an image and an expression and predicts the mask of the objects that the expression describes.
An expression of gRefCOCO describes one object, several objects, or no object of the image.
The dataset contains 278{,}232 expressions for 19{,}994 COCO images~\cite{caesar2018coco}.
We train on its training split and use its validation split to choose the training epoch.
COCO is a dataset for object detection and instance segmentation with 80 object classes.
We use its instance masks for the inputs of the form ``every \{class\}''.
SA-Co/Gold~\cite{carion2026sam} is a benchmark for promptable concept segmentation.
In this task, a model receives an image and a noun phrase and predicts the masks of all instances of the phrase.
Three annotators label every pair of image and noun phrase, and many noun phrases are absent from their image.
SA-Co/Gold is commonly used for evaluation only.
We train on $90\%$ of its images and hold out the remaining $10\%$ for validation.

\paragraph{Evaluation data for images with text.}
We evaluate on the validation splits of six datasets for semantic segmentation.
In this task, a model assigns one class of a fixed set of classes to every pixel of an image.
Open-vocabulary segmentation uses the same datasets but names the classes as text at test time.
Pascal VOC 2012~\cite{everingham2015pascal} contains 1{,}449 validation images with 20 object classes.
V20 uses these classes, and V21 adds a background class.
Pascal Context~\cite{mottaghi2014role} contains 5{,}104 validation images with 59 classes of objects and scene regions.
C59 uses these classes, and C60 adds a background class.
COCO-Stuff~\cite{caesar2018coco} (Stuff) labels the 5{,}000 validation images of COCO with 171 classes, of which 80 are objects and 91 are scene regions.
COCO-Object (Object) uses the same images with the 80 object classes and a background class.
Cityscapes~\cite{cordts2016cityscapes} (City) contains 500 validation images of street scenes with 19 classes and a resolution of $1024 \times 2048$ pixels.
ADE20K~\cite{zhou2017scene,zhou2019semantic} (ADE) contains 2{,}000 validation images of indoor and outdoor scenes with 150 classes.
We report the mean intersection over union (mIoU) over the classes of each setting.
\subsection{Baselines}
\label{app:impl:2d:baselines}

We compare against three groups of methods, organized by their training strategy.

\paragraph{CLIP without training.}
These methods change the last block of the CLIP image encoder at
inference so that the patch tokens keep local information.
MaskCLIP~\cite{zhou2022extract} discards the query-key attention and
uses the value features of the last attention layer as patch features.
SCLIP~\cite{wang2024sclip} replaces the query-key attention with
query-query and key-key attention, so each patch attends to patches
with similar content. ClearCLIP~\cite{lan2024clearclip} traces the noise
in the patch features to the residual connection. It removes the
residual connection and the feed-forward network and keeps only the
output of self attention. NACLIP~\cite{hajimiri2025pay} adds a Gaussian prior to the attention so that each patch attends to its spatial neighbours. None of these methods adds modify CLIP.

\paragraph{CLIP with DINO, without training.}
These methods take localization from DINO and the link to text from
CLIP. ProxyCLIP~\cite{lan2024proxyclip} computes the attention of the
last CLIP block from the patch similarities of a frozen vision
foundation model and applies it to the value features of CLIP.
FreeDA~\cite{barsellotti2024training} builds a bank of prototypes
offline. It generates an image from each COCO caption with Stable
Diffusion, extracts a weak localization mask for each concept from the
diffusion model, and pools DINOv2 features over that mask. At inference,
it retrieves the prototypes closest to the query text and compares them
to DINOv2 features pooled over superpixels. A global CLIP similarity
complements this local score.

\paragraph{Trained alignment between DINO and text.}
These methods keep DINO frozen and learn the alignment from
image--caption pairs. Talk2DINO~\cite{barsellotti2025talking} learns a
mapping from CLIP text embeddings into the patch space of DINOv2. During
training, it pools the patches with each attention head of DINOv2 and
aligns the caption with the head that matches it best.
\texttt{dino.txt}~\cite{jose2025dinov2} follows locked-image tuning. It trains a
text encoder from scratch against a frozen DINOv2 and adds two trainable
transformer blocks on top of the image encoder. It represents the image
by the \texttt{[CLS]} token concatenated with the mean patch token, so
the contrastive loss also reaches the patch tokens.
DINOde~\cite{yoon2026dinode} keeps DINOv3 and the CLIP text encoder
frozen and replaces the one-step mapping of Talk2DINO with an ordinary
differential equation. A velocity network moves each text embedding
towards the DINOv3 feature space in ten Euler steps, and a projection of
the velocity onto the tangent space keeps the embedding on the unit
sphere. A second flow refines the \texttt{[CLS]} token of DINOv3. The
training target concatenates this token with pooled patch features, as
in \texttt{dino.txt}. At inference, DINOde compares the transported text
embeddings to the DINOv3 patch tokens. All three methods supervise the
alignment at global level.

\paragraph{Training data.}
Several baselines see COCO or web-scale data. FreeDA builds its prototypes
from all five captions of every COCO Captions image, although it generates
its own images and never sees those of COCO. Talk2DINO trains on the 83k
images of the COCO Captions 2014 training split, and DINOde on the 118k
images of the COCO 2017 training split, each with their captions.
\texttt{dino.txt} trains on a web pool of 2.3 billion image--text pairs and
samples 650 million of them per epoch. All methods that use CLIP inherit
the vocabulary of its 400 million web image--text pairs, and the OpenCLIP
text encoder of DINOde that of 2 billion pairs. \method trains on 31k
images, namely 17k from gRefCOCO, which are COCO images, and 14k from
SA-Co/Gold. This is 3.8 times fewer images than DINOde and 2.7 times fewer
than Talk2DINO, with dense masks in place of captions as supervision.

\paragraph{Results for Baselines.}
For the baselines, we follow the inference setup of DINOde~\cite{yoon2026dinode}
on all datasets in \Cref{tab:ovs_2d}. We resize each image to a shorter
side of 448 pixels and apply a sliding window of $448 \times 448$ pixels with
a stride of 224 pixels. We average the text embeddings over the standard
prompt templates. We apply no mask refinement. This lets us take the numbers
of the baselines directly from the results without mask refinement in that
paper. The only exception is ProxyCLIP with DINOv3 ViT-L/16, which we run
ourselves with the official code. This variant replaces the DINO backbone of
the original paper, so that ProxyCLIP reads the same visual features as
\method. We keep this setup for the baselines and do not re-evaluate them
under our own procedure, so each result is reported as it is.

\subsection{Inference Procedure}
\label{app:impl:2d:inference}
For each class $c$ of a dataset, we form the input $b_c$ = ``every \{$c$\}''.
We resize each image with bicubic interpolation so that its shorter side has $512$ pixels and keep its aspect ratio.
We cut windows of $448 \times 448$ pixels with a stride of $224$ pixels and resize each window to $512 \times 512$ pixels, the input size of training.
For each window and class, we compute the soft segmentation $\hat{o}^i_c = \sigma(\hat{\pi}_c)\,\sigma(\hat{\omega}^i_c)$ (\cref{eqn:soft_seg}) of every token.
We upsample these maps bilinearly to the window and average them where windows overlap.
We then upsample the averaged maps bilinearly to the resolution of the annotation and assign each pixel the class with the highest $\hat{o}$.
For datasets with a background class, we assign background to every pixel whose highest $\hat{o}$ is below $0.5$.

\section{Implementation Details for OVS of 3D Scenes}
\label{app:impl:3d}
\begin{table}[t]
\centering
\footnotesize
\setlength{\tabcolsep}{4pt}
\renewcommand{\arraystretch}{1.2}
\newcommand{\group}[1]{\addlinespace[3pt]\multicolumn{2}{@{}l}{\textbf{#1}}\\\addlinespace[1pt]}
\caption{\textbf{Implementation details} for 3D scenes with text.}
\label{tab:impl-3d-text}
\begin{tabularx}{\columnwidth}{@{}l>{\raggedright\arraybackslash}X@{}}
\toprule
\group{Frozen encoders and inputs}
\quad $\Phi_A$ & Sonata (5 levels, 1{,}232 ch.) \\
\quad $\Phi_B$ & Recap-CLIP ViT-L/16 text \\
\quad Input $a$ & 250k points \\
\quad Tokens of $a$ & 10\,cm cubes, $\le$\,8{,}192 per crop \\
\quad Token representing $b$ & last \\
\quad Positional encoding $\rmP$ & 3D sinusoidal, 10\,cm per step \\
\group{Architecture of $F$}
\quad Width $d$ & 384 \\
\quad Layers & 4 \\
\quad Heads & 8 \\
\quad MLP ratio & 4 \\
\quad Dropout & 0.1 \\
\quad Trainable parameters & 9.5M \\
\group{Training data}
\quad Training set & Multi3DRefer train (562 scenes) \\
\quad Validation set & Multi3DRefer val (141 scenes) \\
\quad Inputs $b_r$ per $a$ & 2 + 2 descriptions, 2 + 2 labels \\
\group{First stage}
\quad Epochs & 100 \\
\quad Peak learning rate & $2 \times 10^{-4}$ \\
\quad Start of second stage & last epoch \\
\group{Second stage}
\quad Epochs & 100 \\
\quad Peak learning rate & $1 \times 10^{-4}$ \\
\group{Optimization (both stages)}
\quad Batch size $n$ & 8 scenes \\
\quad Optimizer & AdamW, weight decay 0.01, gradient clipping at norm 1 \\
\quad Schedule & linear warmup over 200 steps, cosine decay to $5\%$ of the peak \\
\quad Temperature $\tau$ & 0.07 \\
\quad Loss weights & $\lambda_{\mathrm{align}} = 0.1$ (first stage: 1), $\lambda_{\mathrm{gram}} = 0.1$, $\lambda_{\mathrm{cls}} = 1$, $\lambda_{\mathrm{rank}} = 0.1$, $\lambda_{\mathrm{ovl}} = 1$ \\
\group{Compute}
\quad Hardware & 1 NVIDIA H200 GPU \\
\quad Training time & 3\,h 43\,min \\
\bottomrule
\end{tabularx}
\end{table}
\paragraph{Experimental Setup.}
$\Phi_A$ is Sonata~\cite{wu2025sonata}, a point transformer trained by self-distillation on point clouds alone. We sample 250{,}000 points from each ScanNet~\citep{dai2017scannet} scan.
We concatenate the per-point features of the five Sonata~\citep{wu2025sonata} levels into 1{,}232 channels.
We then average these features within the 10\,cm tokens of Volt~\cite{yilmaz2026volt}, which are cubes of $5^3$ voxels of 2\,cm.
$\rmP$ contains sinusoidal encodings of the token centers, with one step per 10\,cm.
During training, if a scene has more than 8{,}192 tokens, we pick a random token and keep only the 8{,}192 tokens closest to it. 
We pad the scenes of a batch to the same length and mask the padding in attention, pooling and all losses.
$\Phi_B$ is the text encoder of Recap-CLIP ViT-L/16~\citep{li2025what}.
We train on the 562 ScanNet train scenes of Multi3DRefer~\citep{zhang2023multi3drefer}, which contain 43{,}791 descriptions.
Of these descriptions, 38{,}929 refer to at least one object and 4{,}862 refer to no object.
We add inputs of the form ``every \{label\}'' over the 290 raw ScanNet labels that occur in at least two training scenes.
Such an input refers to every object whose label ends with the given label, so ``every chair'' includes office chairs.
A label is absent from a scene only if no annotated object in the scene has a matching label, shares a word with it, or has the same NYU40~\citep{Silberman:ECCV12} class.
The $R$ inputs of a scene are its descriptions and these labels.
From these we sample up to two descriptions of objects in $a$, two descriptions of nothing in $a$, two present labels and two absent labels.
$o^i_r$ is the fraction of the points of token $\rvx^i_a$ that belong to the objects $b_r$ describes.
$\mathcal{C}_r$ contains the NYU40 classes of these objects. \Cref{tab:impl-3d-text} shows the hyperparameters we used.

\subsection{Baselines}
\label{app:impl:3d:baselines}
All baselines train a sparse convolutional 3D network so that its point
features match text embeddings. They differ in where the supervision
comes from.

\paragraph{Distillation from 2D features.}
OpenScene~\cite{peng2023openscene} projects the pixel features of a
language-aligned 2D segmentation model onto the points and trains the 3D
network to regress them. We compare against OpenScene-3D, the variant
that uses only this 3D network at inference and needs no images.

\paragraph{Supervision from generated captions.}
The other baselines caption the RGB-D frames of each scene with 2D
models, associate each caption with a set of points, and train the 3D
network with a contrastive loss between points and captions. They differ
in the regions and in the captions. PLA~\cite{ding2023pla} captions
whole images and assigns each caption to the scene, to the points
visible in the view, or to the points shared by overlapping views.
RegionPLC~\cite{yang2024regionplc} captions image regions given by
bounding boxes, which yields denser supervision but coarse region
boundaries. OV3D~\cite{Jiang_2024_CVPR} asks a vision--language model to
name and describe the entities in each image and grounds each entity to
pixels with a segmentation model. Mosaic3D~\cite{lee2025mosaic3d}
segments each frame with Grounded-SAM2 and SEEM, describes each mask
with a region-aware vision-language model, and projects the masks onto
the points. We report the Mosaic3D model trained on ScanNet only, which
has 43.7M parameters.

\paragraph{Training data.}
All rows in \Cref{tab:ovs_3d} train on ScanNet scenes, and they differ
in the supervision. The baselines caption the frames of the 1{,}201
training scans with 2D models. This yields many captions per scene, but
the text is noisy and the regions are imprecise. \method instead
trains on the referring descriptions and labels of Multi3DRefer, which
cover 562 scenes. With fewer than half of the scenes and 9.5M
trainable parameters, \method outperforms all baselines on three
of the four benchmarks.

\paragraph{Results for Baselines.}
We take all baseline numbers from Mosaic3D~\cite{lee2025mosaic3d}. For
OpenScene-3D, its authors evaluate the official checkpoint. For
RegionPLC, they retrain the model themselves, which provides results on
ScanNet++ and Matterport3D. The numbers of PLA and OV3D come from the
respective papers, which report only the two ScanNet benchmarks. All
numbers exclude the background classes wall, floor and ceiling.
\subsection{Datasets}
\label{app:impl:3d:datasets}

ScanNet~\cite{dai2017scannet} contains 1{,}513 RGB-D scans of indoor scenes with reconstructed meshes, object masks and object labels.
It is commonly used for semantic segmentation and instance segmentation of 3D scenes.
Multi3DRefer~\cite{zhang2023multi3drefer} is a dataset for 3D visual grounding on ScanNet scans.
In this task, a model receives a scan and a description and predicts the objects that the description refers to.
A description of Multi3DRefer refers to zero, one, or several objects of the scan.
The dataset contains 61{,}926 descriptions for 800 scans.
We train on its training split and use its validation split to choose the training epoch.
We evaluate on four benchmarks for semantic segmentation of 3D scenes.
ScanNet20 and ScanNet200~\cite{rozenberszki2022language} label the 312 validation scans of ScanNet with 20 and 200 classes.
ScanNet++~\cite{yeshwanth2023scannet++} contains laser scans of indoor scenes with a higher resolution and a different set of classes than ScanNet.
Matterport3D~\cite{Matterport3D} contains RGB-D scans of 90 buildings.
Following Mosaic3D~\cite{lee2025mosaic3d}, we report foreground mIoU and foreground mean accuracy, excluding wall, floor and ceiling.

\section{Implementation Details for Image Localization in 3D}
\label{app:impl:3dimg}

\begin{table}[t]
\centering
\footnotesize
\setlength{\tabcolsep}{4pt}
\renewcommand{\arraystretch}{1.2}
\newcommand{\group}[1]{\addlinespace[3pt]\multicolumn{2}{@{}l}{\textbf{#1}}\\\addlinespace[1pt]}
\caption{\textbf{Implementation details} for 3D scenes with images.}
\label{tab:impl-3d-image}
\begin{tabularx}{\columnwidth}{@{}l>{\raggedright\arraybackslash}X@{}}
\toprule
\group{Frozen encoders and inputs}
\quad $\Phi_A$ & Sonata (5 levels, 1{,}232 ch.) \\
\quad $\Phi_B$ & DINOv3 ViT-L/16 \\
\quad Input $a$ & 250k points \\
\quad Tokens of $a$ & 10\,cm cubes, $\le$\,8{,}192 per crop \\
\quad Token representing $b$ & \texttt{[CLS]} \\
\quad Positional encoding $\rmP$ & 3D sinusoidal, 10\,cm per step \\
\group{Architecture of $F$}
\quad Width $d$ & 384 \\
\quad Layers & 4 \\
\quad Heads & 8 \\
\quad MLP ratio & 4 \\
\quad Dropout & 0.1 \\
\quad Trainable parameters & 9.6M \\
\group{Training data}
\quad Training set & ScanNet train (1{,}201 scans, 18{,}950 frames) \\
\quad Validation set & ScanNet val (312 scans, 5{,}292 frames) \\
\quad Inputs $b_r$ per $a$ & 2 + 2 frames \\
\group{First stage}
\quad Epochs & 50 \\
\quad Peak learning rate & $3.5 \times 10^{-4}$ \\
\quad Start of second stage & most positive regions \\
\group{Second stage}
\quad Epochs & 100 \\
\quad Peak learning rate & $1.7 \times 10^{-4}$ \\
\group{Optimization (both stages)}
\quad Batch size $n$ & 24 scenes \\
\quad Optimizer & AdamW, weight decay 0.01, gradient clipping at norm 1 \\
\quad Schedule & linear warmup over 200 steps, cosine decay to $5\%$ of the peak \\
\quad Temperature $\tau$ & 0.07 \\
\quad Loss weights & $\lambda_{\mathrm{align}} = 0.1$ (first stage: 1), $\lambda_{\mathrm{gram}} = 0.1$, $\lambda_{\mathrm{cls}} = 1$, $\lambda_{\mathrm{rank}} = 0.1$, $\lambda_{\mathrm{ovl}} = 1$ \\
\group{Compute}
\quad Hardware & 1 NVIDIA H200 GPU \\
\quad Training time & 3\,h 40\,min \\
\bottomrule
\end{tabularx}
\end{table}

\begin{table}[t]
\centering
\scriptsize
\setlength{\tabcolsep}{2.7pt}
\begin{tabularx}{\linewidth}{@{}l >{\raggedright\arraybackslash}X >{\raggedright\arraybackslash}X@{}}
\toprule
Label & Condition on $(\rvx_{pr}, \rvy_{qs})$ & Explanation \\
\midrule
\ding{51} & $\rvo_{qs} \neq \vzero$, $q = p$, $\mathrm{IoU}(\rvo_{qs}, \rvo_{pr}) \geq \delta$ & $b_{qs}$ and $b_{pr}$ see mostly the same part of $a_p$ \\
\ding{55} & $\rvo_{qs} \neq \vzero$, $q = p$, $\mathrm{IoU}(\rvo_{qs}, \rvo_{pr}) = 0$ & $b_{qs}$ and $b_{pr}$ see disjoint parts of $a_p$ \\
\ding{55} & $\rvo_{qs} \neq \vzero$, $q \neq p$ & $b_{qs}$ is a frame of another scan \\
\ding{55} & $\exists\, t \in [m]$, $b_{qs} = b_{pt}$, $\rvo_{pt} = \vzero$ & $b_{qs}$ is absent from $a_p$ \\
\bottomrule
\end{tabularx}
\caption{Labels of a pair $(\rvx_{pr}, \rvy_{qs})$ when $A$ and $B$ both have spatial properties. $\mathrm{IoU}$ is the intersection over union of the tokens with non-zero overlap. The first matching row decides the label, and we leave a pair unlabeled if no row matches.}
\label{tab:labels_spatial}
\vspace{-8pt}
\end{table}

\paragraph{Experimental Setup.}
$\Phi_B$ is DINOv3 ViT-L/16, the same encoder as $\Phi_A$ for images with text.
We resize each frame to $512 \times 512$ pixels. $\Phi_A$, the tokens and $\rmP$ follow the setting of 3D scenes with text, with points sampled from the \texttt{\_vh\_clean\_2} meshes of ScanNet~\citep{dai2017scannet}.
The inputs $b_r$ are frames of the ScanNet 25k-frame subset, which contains every 100th frame of each scan.
We resize each frame to $512 \times 512$ pixels and encode it with DINOv3 ViT-L/16.
We compute visibility in the color camera of each frame and discard frames in which less than $2\%$ of the points of the scan are visible.
We train on 1{,}201 ScanNet train scans with 18{,}950 frames.
For each scene we sample two frames of the same scan and two frames of other scans.
Half of the frames of other scans come from rooms of the same scene type or from the 20 rooms with the most similar mean \texttt{[CLS]} token.
We set $\delta = 0.3$ (\Cref{sec:spatial}).
During training, we crop each scene to 8{,}192 tokens around a region visible in one of its frames.
We leave a frame of the same scan unlabeled if less than half of its visible points lie inside the crop.
We use the 312 ScanNet val scans with 5{,}292 frames for validation.
After every fifth epoch of the first stage, we compute for each validation frame $b_r$ the most similar region $\rvx_{ps}$ (\cref{eqn:pool}) among the regions of all other validation frames.
The second stage starts from the weights of the epoch with the most frames whose most similar region is a positive.
We evaluate the second stage on the validation set every five epochs.
With 24 scenes per batch, we use higher peak learning rates than in the other two settings.

\paragraph{Training Data.}
ScanNet also provides the RGB frames from which each scan is reconstructed, with the camera pose of every frame.
These frames are commonly used for 3D reconstruction and for semantic segmentation of images.
We use the frames as inputs $b_r$ and the scans as $a$ (\Cref{sec:spatial}).
We train on the 1{,}201 training scans and use the 312 validation scans for validation.

\section{Additional Experiments \& Ablations}
\label{app:ablations}

\subsection{Semantic Correspondence}
\label{sec:semantic}
We test whether aligning the tokens of $a$ with text degrades the features of $\Phi_A$ \ref{rq3}.
We measure this with semantic correspondence on SPair-71k~\citep{min2019spair}, which contains 70{,}958 image pairs of 18 classes.
Each pair shows two different instances of one class, and the task is to match annotated keypoints of the first image to the second image, which evaluates the local semantics of tokens.
\begin{table}[t]
\centering
\caption{\textbf{Semantic correspondence on SPair-71k.} \best{Best} and \second{2\textsuperscript{nd} best} are highlighted.}
\footnotesize
\setlength{\tabcolsep}{2pt}
\begin{tabular}{l c}
    \toprule
    Method & PCK@0.1 $\uparrow$ \\
    \midrule
    CLIP ViT-L/14~\citep{radford2021learning} & 28.8 \\
    SigLIP 2 So400m/14~\citep{tschannen2025siglip} & 43.6 \\
\texttt{dino.txt}~\citep{jose2025dinov2,siméoni2025dinov3} & \second{50.5} \\
    \method + DINOv3 & \best{56.1} \\
    \midrule
    DINOv3 (frozen) & 58.7 \\
    \bottomrule
\end{tabular}
\label{tab:spair}
\end{table}
SPair-71k does not provide captions, so we evaluate the tokens $\tilde{\rmX}_a$, which \method computes from the image alone, and compare them with the tokens $\rmX_a$ of the frozen $\Phi_A$.
We match keypoints with $\tilde{\rmX}_a$ and with $\rmX_a$ using the same procedure, so the difference in accuracy isolates the effect of the projection into the shared space.
We compare with CLIP~\citep{radford2021learning} and SigLIP~2~\citep{tschannen2025siglip}, which train the image encoder jointly with text, with \texttt{dino.txt}~\citep{jose2025dinov2,siméoni2025dinov3}, which aligns the same frozen DINOv3 with text and therefore differs from \method only in the alignment method, and with frozen DINOv3, whose tokens $\rmX_a$ are the input of \method and give the accuracy before alignment. \Cref{tab:spair} reports the results.
The tokens $\tilde{\rmX}_a$ of \method reach 56.1 PCK@0.1, the highest among the text-aligned methods, compared with 58.7 for frozen DINOv3.
The tokens of \method therefore remain aligned with text and retain the correspondence accuracy of $\Phi_A$.

\subsection{Dense vs caption supervision}
\label{sec:dense_caption}

\begin{table}[t]
  \centering
  \footnotesize
  \setlength{\tabcolsep}{3.5pt}
  \renewcommand{\arraystretch}{1.05}
  \caption{\textbf{Dense vs.\ caption supervision.} mIoU (\%) of \method trained on the gRefCOCO images with the same hyperparameters. Dense: every $b_r$ supervises a region of $a$. Caption: COCO captions of the same images supervise $a$ as a whole, without $h_{\mathrm{ovl}}$. \best{Best} per encoder pair is highlighted.}
  \label{tab:ablation_supervision_encoders}
  \begin{tabular}{llccccc}
    \toprule
    Vision & Text & Sup. & ADE & VOC21 & C59 & Stuff \\
    \midrule
    \multirow{4}{*}{DINOv3-L}
      & \multirow{2}{*}{RoBERTa} & Dense   & \best{6.96} & \best{82.48} & \best{23.64} & \best{20.13}  \\
      &                          & Caption & 4.47 & 25.74 & 13.90 & 8.75  \\
    \cmidrule(lr){2-7}
      & \multirow{2}{*}{CLIP}    & Dense   & \best{9.52} & \best{83.03} & \best{27.99} & \best{24.45}  \\
      &                          & Caption & 7.39 & 26.63 & 15.61 & 10.79  \\
    \midrule
    \multirow{4}{*}{I-JEPA-H}
      & \multirow{2}{*}{RoBERTa} & Dense   & \best{5.03} & \best{75.32} & \best{21.01} & \best{16.32}  \\
      &                          & Caption & 2.46 & 4.88 & 11.13 & 6.54  \\
    \cmidrule(lr){2-7}
      & \multirow{2}{*}{CLIP}    & Dense   & \best{6.28} & \best{76.63} & \best{24.42} & \best{19.23}  \\
      &                          & Caption & 3.25 & 8.78 & 11.24 & 6.91  \\
    \bottomrule
  \end{tabular}
\end{table}
We test whether \method needs dense supervision or whether captions suffice.
We train two variants on the gRefCOCO images with the same hyperparameters, for two image encoders (DINOv3~\citep{siméoni2025dinov3}, I-JEPA~\citep{assran2023self}) and two text encoders (RoBERTa~\citep{liu2019roberta}, CLIP~\citep{radford2021learning}).
The dense variant is \method as described in \Cref{sec:method}, where every $b_r$ supervises a region of $a$ through $\rvo_r$.
The caption variant replaces every $b_r$ by a COCO caption of the same image, which describes $a$ as a whole and states no region.
We therefore set $\rvo_r = \vone$ in \Cref{eqn:pool}, so that $\mathcal{L}_{\mathrm{align}}$ pairs the caption with the average of all tokens of $a$, train $h_{\mathrm{pres}}$ to predict whether a caption describes $a$, and remove $h_{\mathrm{ovl}}$ and $\mathcal{L}_{\mathrm{ovl}}$, because no overlap is available. The caption variant assigns classes by the similarity between the tokens $\tilde{\rmX}_a$ and the class names in the shared token space, weighted by the predicted presence.

\Cref{tab:ablation_supervision_encoders} shows that dense supervision yields a higher mIoU than caption supervision for all four encoder pairs on all four benchmarks.
With DINOv3 and CLIP, the mIoU drops from 83.03 to 26.63 on VOC21 and from 24.45 to 10.79 on COCO-Stuff when captions replace the dense supervision.
A caption states which objects appear in $a$ but not which tokens they cover, so a model can match a caption to an image without relating individual tokens~\citep{bleeker2024demonstrating,yuksekgonul2023when,park2024rococo}.
The data, the encoders, and the hyperparameters are the same in both variants, so the difference stems from the supervision alone: \method learns the dense relationships between the tokens of $a$ and $b$ from dense supervision, and does not learn them from captions \ref{d:relational}.

\begin{figure}[t]
    \centering
    \includegraphics[width=0.8\linewidth]{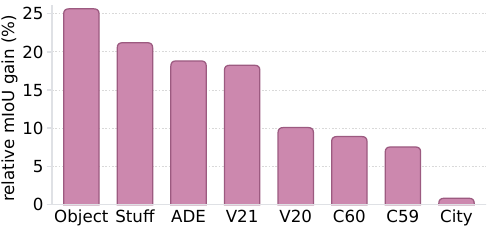}
    \caption{Relative mIoU gain of \method with DINOv3 and CLIP when each token takes the class with the highest soft segmentation $\hat{o}^i_r$, compared with the highest overlap $\sigma(\hat{\omega}^i_r)$ alone. The presence prediction improves mIoU on all benchmarks }
    \label{fig:presence_gain}
\end{figure}

\subsection{Expressions Without a Target}
\label{app:nacc}
\begin{table}[t]
\centering
\small
\setlength{\tabcolsep}{3.5pt}
\begin{tabular}{@{}l cc cc cc@{}}
\toprule
& \multicolumn{2}{c}{val} & \multicolumn{2}{c}{testA} & \multicolumn{2}{c}{testB} \\
\cmidrule(lr){2-3} \cmidrule(lr){4-5} \cmidrule(l){6-7}
Method & gIoU & N-acc & gIoU & N-acc & gIoU & N-acc \\
\midrule
DINOde~\cite{yoon2026dinode} & \second{23.6} & 10.5 & \second{34.1} & 15.1 & 27.3 & 16.0 \\
\texttt{dino.txt}~\cite{jose2025dinov2,siméoni2025dinov3} & 28.3 & \second{24.3} & 25.7 & \second{23.4} & \second{27.4} & \second{22.3} \\
\method & \best{66.5} & \best{67.9} & \best{64.0} & \best{60.4} & \best{58.0} & \best{63.1} \\
\bottomrule
\end{tabular}
\caption{\textbf{Generalized referring expression segmentation} on
gRefCOCO~\cite{liu2023gres}. \best{Best} and
\second{2\textsuperscript{nd} best} results are highlighted.}
\label{tab:gres}
\end{table}

\ref{rq2} asks whether relating all tokens jointly localizes $b$ in
$a$ more accurately than comparing them independently. An expression
that describes nothing in the image tests this directly, since the
correct mask is empty and no single token can show that.
gRefCOCO~\citep{liu2023gres} contains such expressions in all of its
splits. We report N-acc, the fraction of them with an empty mask, and
gIoU~\citep{liu2023gres}, the mean IoU over all expressions, in which
an expression that describes nothing counts as one if its mask is
empty and as zero otherwise. We compare with
DINOde~\citep{yoon2026dinode} and
\texttt{dino.txt}~\citep{jose2025dinov2,siméoni2025dinov3}, run with
their released weights and sliding-window inference, and with the
expression in place of the class names. A pixel belongs to their mask
if its score for the expression is higher than for every background
word. For \method, the mask contains the tokens with
$\sigma(\hat{\omega}^i_r) \geq 0.5$ if $\sigma(\hat{\pi}_r) \geq 0.5$,
and is empty otherwise. 

The three splits give the same result (\Cref{tab:gres}). Both
baselines return a non-empty mask for more than three quarters of the
expressions that describe nothing. They compare each pixel with the
expression independently, so a single pixel with a higher score for
the expression than for the background words gives a non-empty mask.
\method predicts with $h_\mathrm{pres}$ from all tokens jointly
whether the expression describes anything in the image, and its N-acc
is at least 37 points above both baselines. Its gIoU is at least 29 points higher, which follows in part from
N-acc, since an expression that describes nothing has an IoU of zero
unless its mask is empty. Relating all tokens jointly therefore
establishes whether $b$ is in $a$ at all, which comparing them
independently does not \ref{rq2}.

\subsection{Additional Ablations}
\label{sec:additional_ablations}

\begin{table}[t]
  \centering
  
  \setlength{\tabcolsep}{3.5pt}
  \caption{\textbf{Ablation of the two training stages and of the positional encodings $\rmP$}, with DINOv3 and CLIP. mIoU (\%). \best{Best} and \second{2\textsuperscript{nd} best} are highlighted.}
  \label{tab:additional_ablations}
  \begin{tabular}{l|ccc}
    \toprule
    Variant & V20 & City & ADE \\
    \midrule
    \method & \best{96.8} & \best{44.6} & \best{23.2} \\
    \midrule
    Single stage & \second{96.7} &  \second{42.6} & 21.4 \\
    w/o $\rmP$   & 96.4  & 39.7 & \second{21.5} \\
    \bottomrule
  \end{tabular}
\end{table}

\paragraph{Two training stages.}
\method trains in two stages.
The first stage trains only the projections $\rmW_A$ and $\rmW_B$ with $\mathcal{L}_{\mathrm{align}}$ and $\mathcal{L}_{\mathrm{gram}}$, and the second stage trains all components with $\mathcal{L}_{\mathrm{total}}$ (\Cref{eqn:total_loss}).
The steering transformer $F$ therefore starts from tokens $\tilde{\rmX}_a$ and $\tilde{\rmY}_b$ that already lie in a shared token space.
We test whether this is necessary with a variant that skips the first stage and trains all components with $\mathcal{L}_{\mathrm{total}}$ from the start, for 100 epochs.
In this variant, $\rmW_A$ and $\rmW_B$ start from their random initialization, so during the first epochs $F$ receives tokens of two feature spaces that are unrelated to each other, and $\mathcal{L}_{\mathrm{align}}$ has to align them while $\mathcal{L}_{\mathrm{cls}}$, $\mathcal{L}_{\mathrm{rank}}$, and $\mathcal{L}_{\mathrm{ovl}}$ already train $F$ to learn dense relationships between them.
The single-stage variant trains with $\mathcal{L}_{\mathrm{total}}$ for more epochs than the second stage of \method (100 instead of 75), so a lower accuracy does not stem from a shorter training of $F$.
\Cref{tab:additional_ablations} shows that the single-stage variant reaches an mIoU of 42.6 on Cityscapes and 21.4 on ADE20K, compared with 44.6 and 23.2 for \method.
Learning the shared token space before the steering transformer therefore improves dense alignment, which agrees with the ablation of $\mathcal{L}_{\mathrm{align}}$ in \Cref{tab:loss_ablation}: in both cases, $F$ has to relate tokens that are not yet aligned \ref{d:space}.

\paragraph{Positional encodings.}
\method adds fixed 2D sinusoidal positional encodings $\rmP$ to the tokens $\tilde{\rmX}_a$ before the steering transformer, so the input of $F$ contains $\tilde{\rmX}_a + \rmP$.
We train a variant without $\rmP$, whose input contains $\tilde{\rmX}_a$ instead, and keep everything else unchanged, including both training stages.
Without $\rmP$, the self-attention of $F$ is invariant to the order of the tokens of $a$, so $F$ can infer the location of a token only from the information about position that the features of the frozen $\Phi_A$ retain.
Location matters in two places.
First, the training data contains descriptions that refer to a location, such as ``right sheep'' (\Cref{fig:training_data}), and $F$ can only separate the described instance from other instances of the same class if it has access to the location of each token.
Second, $h_{\mathrm{ovl}}$ predicts the overlap of each token, and neighboring tokens tend to have similar overlaps, which $F$ can exploit only if it can identify neighbors.
\Cref{tab:additional_ablations} shows that the variant without $\rmP$ reaches an mIoU of 39.7 on Cityscapes and 21.5 on ADE20K, compared with 44.6 and 23.2 for \method.
Explicit positional encodings therefore help $F$ relate neighboring tokens of $a$ \ref{d:dense}.
The difference is small on VOC, because class names do not refer to locations, and the features of $\Phi_A$ already separate objects.

\section{More Qualitative Examples}
\label{app:qualitative}

\subsection{Qualitative Results on 2D}
This section complements the discussion of \Cref{tab:ovs_2d} in
\Cref{sec:exp_images} with three figures.
\Cref{fig:qualitative_absent} compares \method with
DINOde~\citep{yoon2026dinode} on a Cityscapes image whose query set leaves the
road unnamed and contains two absent classes. DINOde takes a softmax over the
queries, so it spreads the probability of every pixel over the listed classes.
Its ``car'' map extends onto the road, and ``dog'' and ``notebook'' keep
nonzero probability. \method scores each query independently and returns empty
maps for the absent classes. The same figure shows a failure of \method on
thin objects, where it misses most of the poles that DINOde finds.
\Cref{fig:qualitative_granularity} shows an ADE20K image whose ground
truth contains four classes. \method localizes six further ADE20K classes that
are visible in the image and absent from its annotation, such as the windows,
the doors and the balcony railings. It also finds the pavement under the name
``floor'' and not under the annotated name ``earth''. The benchmark counts
such predictions as errors, which explains a part of the gap on ADE20K.
\Cref{fig:qualitative_text} shows free-form text queries on COCO images.
\method separates instances of the same class by position and by attribute,
and it returns all instances for a plural query.

\input{sec_arxiv/qualitative_absent_queries}
\input{sec_arxiv/qualitative_label_granularity}
\input{sec_arxiv/qualitative_2d_appendix}

\subsection{Qualitative Results on 3D}

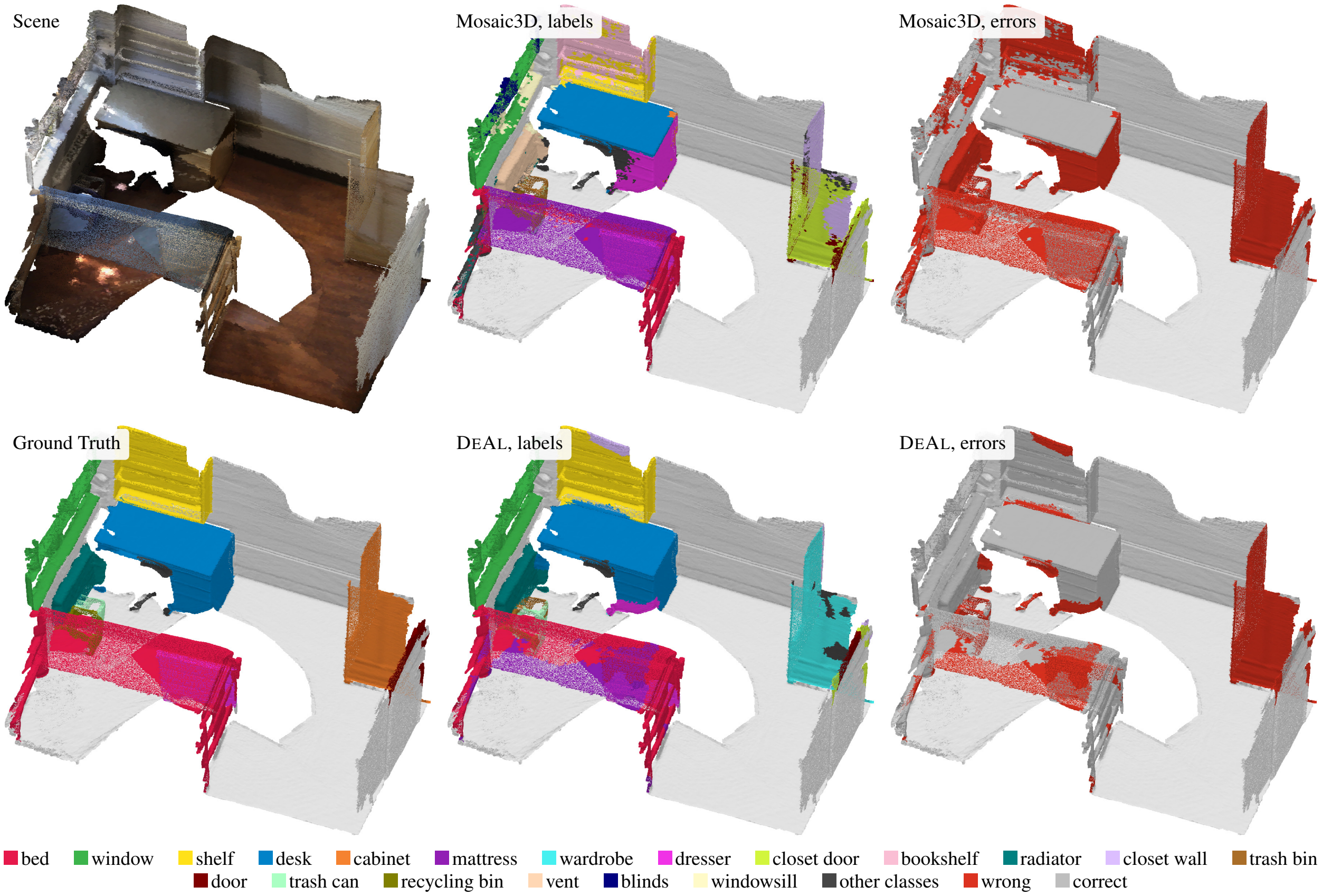
\begin{figure*}[t]
  \centering
  \begin{tikzpicture}[
      tile/.style={inner sep=0pt, outer sep=0pt, anchor=north west},
      tag/.style={anchor=north west, font=\scriptsize,
                  inner xsep=3pt, inner ysep=2.6pt, outer sep=2pt, align=center,
                  text height=4.7pt, text depth=1.2pt,
                  fill=white, fill opacity=0.9, text opacity=1, rounded corners=1.5pt}]
    \def\gap{2pt}
    \def\qdir{fig/fig_qualitative}
    \pgfmathsetlengthmacro{\wA}{(0.95*\textwidth - 2*\gap)/3} 
    \pgfmathsetlengthmacro{\hA}{0.951*\wA}                

    \newcommand{\qualrow}[2]{%
      \foreach \file/\name [count=\i from 0] in {#2} {
        \node[tile] (t) at ({\i*(\wA+\gap)}, {-#1*(\hA+\gap)})
          {\includegraphics[width=\wA]{\qdir/scene0277_\file.jpg}};
        \node[tag] at (t.north west) {\name};
      }}

    \qualrow{0}{scene/Scene, mosaic3d_labels/{Mosaic3D, labels}, mosaic3d_errors/{Mosaic3D, errors}}
    \qualrow{1}{gt/Ground Truth, deal_labels/{\method, labels}, deal_errors/{\method, errors}}
  \end{tikzpicture}

  \vspace{2pt}
  \newcommand{\clsbox}[2]{\mbox{{\color[RGB]{#1}\rule{5pt}{5pt}}\,#2}}
  \parbox{0.95\textwidth}{\centering\scriptsize
    \clsbox{230,25,75}{bed} \quad
    \clsbox{60,180,75}{window} \quad
    \clsbox{255,225,25}{shelf} \quad
    \clsbox{0,130,200}{desk} \quad
    \clsbox{245,130,48}{cabinet} \quad
    \clsbox{145,30,180}{mattress} \quad
    \clsbox{70,240,240}{wardrobe} \quad
    \clsbox{240,50,230}{dresser} \quad
    \clsbox{210,245,60}{closet door} \quad
    \clsbox{250,190,212}{bookshelf} \quad
    \clsbox{0,128,128}{radiator} \quad
    \clsbox{220,190,255}{closet wall} \quad
    \clsbox{170,110,40}{trash bin} \quad
    \clsbox{128,0,0}{door} \quad
    \clsbox{170,255,195}{trash can} \quad
    \clsbox{128,128,0}{recycling bin} \quad
    \clsbox{255,215,180}{vent} \quad
    \clsbox{0,0,128}{blinds} \quad
    \clsbox{255,250,200}{windowsill} \quad
    \clsbox{70,70,70}{other classes} \quad \clsbox{220,50,32}{wrong} \quad \clsbox{190,190,190}{correct}}
   \caption{\textbf{Open-vocabulary segmentation of a ScanNet200 scene.}
  The top row shows the scene and the prediction of
  Mosaic3D~\citep{lee2025mosaic3d}, and the bottom row shows the ground truth
  and the prediction of \method. The label panels color each point by its
  class, and the error panels mark wrong points in red and correct points in
  gray. Both methods choose among the 197 foreground classes. Points that the
  benchmark ignores (wall, floor, unannotated) are light gray.}
  \label{fig:qualitative_3d}
  \vspace{-0.1in}
\end{figure*}

\Cref{fig:qualitative_3d} compares \method with
Mosaic3D~\citep{lee2025mosaic3d} on a ScanNet200 validation scene and shows
both sides of the trade-off from \Cref{sec:exp_3d}. The scene contains
11 annotated foreground classes. Mosaic3D predicts 33 classes, and the 23
classes that are absent from the scene cover 54\% of the annotated points. It
labels 78\% of the radiator as ``vent'' and 35\% of the window as ``blinds'' or
``windowsill''. It also splits single objects between related classes. The
desk is 50\% ``desk'' and 38\% ``dresser'', and the shelf unit is 67\%
``bookshelf'' and 33\% ``shelf''. \method predicts ``vent'' and ``blinds'' as
absent and labels 91\% of the radiator, all of the window, 89\% of the desk and
89\% of the shelf unit correctly. Overall, \method labels 64\% of the annotated
points correctly and Mosaic3D 37\%.

\method predicts 16 classes, and its 7 absent classes cover 29\% of the
annotated points. Most of these points belong to the cabinet on the right.
\method labels 93\% of it as ``wardrobe'', because the presence head scores
``wardrobe'' (0.99) above the annotated class ``cabinet'' (0.40). One wrong
presence decision therefore costs the whole object, which lowers the
per-class accuracy. The presence head also does not separate near-synonymous
labels. It scores ``chair'' and ``office chair'' as present, and both methods
label the chair as ``office chair''. Mosaic3D is more accurate on the dresser,
which \method partly assigns to the bed above.

\Cref{fig:qualitative_replica} shows text queries on an apartment from
Replica~\citep{straub2019replica}, a dataset that \method has not seen during
training. \method finds chairs, tables, pillows and lamps in all rooms where
they occur, and it separates the armchairs from the dining chairs. For
``every bathtub'', the presence head predicts an empty mask.
The model trains on single ScanNet rooms, and the apartment is several times
larger, so the alignment transfers across both dataset and scene scale.
Relations between objects do not transfer. The query ``this is a chair. it is
at the desk'' responds on all chairs with similar probability (0.78 on the
desk chair and 0.77 elsewhere). We attribute this to the small amount of
dense supervision, since Multi3DRefer covers only the ScanNet training
scenes.

\input{sec_arxiv/qualitative_3d_replica}

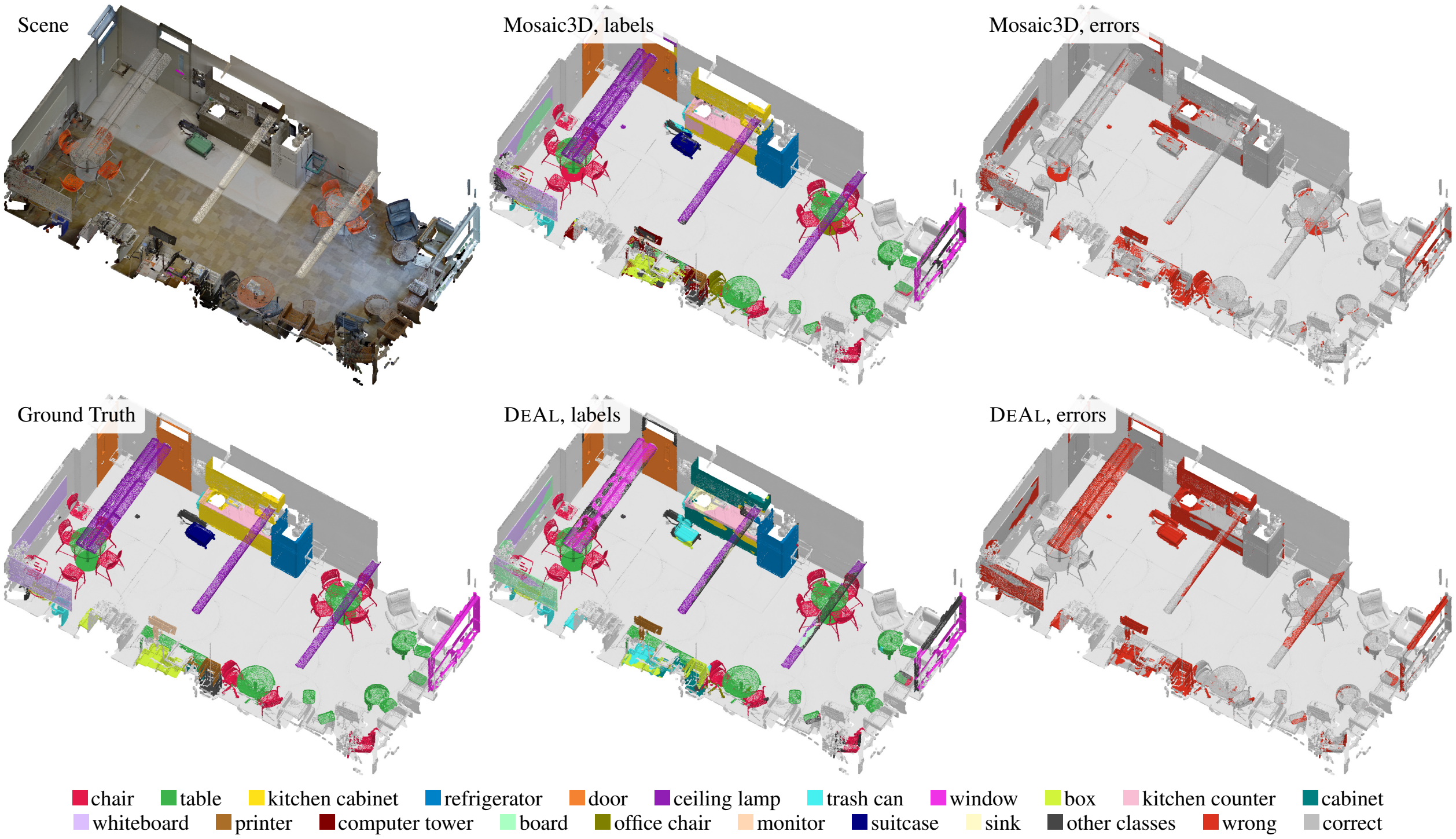
\begin{figure*}[t]
  \centering
  \begin{tikzpicture}[
      tile/.style={inner sep=0pt, outer sep=0pt, anchor=north west},
      tag/.style={anchor=north west, font=\scriptsize,
                  inner xsep=3pt, inner ysep=2.6pt, outer sep=2pt, align=center,
                  text height=4.7pt, text depth=1.2pt,
                  fill=white, fill opacity=0.9, text opacity=1, rounded corners=1.5pt}]
    \def\gap{2pt}
    \def\qdir{fig/fig_qualitative}
    \pgfmathsetlengthmacro{\wA}{(0.95*\textwidth - 2*\gap)/3} 
    \pgfmathsetlengthmacro{\hA}{0.7996*\wA}                

    \newcommand{\qualrow}[2]{%
      \foreach \file/\name [count=\i from 0] in {#2} {
        \node[tile] (t) at ({\i*(\wA+\gap)}, {-#1*(\hA+\gap)})
          {\includegraphics[width=\wA]{\qdir/scannetpp_\file.jpg}};
        \node[tag] at (t.north west) {\name};
      }}

    \qualrow{0}{scene/Scene, mosaic3d_labels/{Mosaic3D, labels}, mosaic3d_errors/{Mosaic3D, errors}}
    \qualrow{1}{gt/Ground Truth, deal_labels/{\method, labels}, deal_errors/{\method, errors}}
  \end{tikzpicture}

  \vspace{2pt}
  \newcommand{\clsbox}[2]{\mbox{{\color[RGB]{#1}\rule{5pt}{5pt}}\,#2}}
  \parbox{0.95\textwidth}{\centering\scriptsize
    \clsbox{230,25,75}{chair} \quad
    \clsbox{60,180,75}{table} \quad
    \clsbox{255,225,25}{kitchen cabinet} \quad
    \clsbox{0,130,200}{refrigerator} \quad
    \clsbox{245,130,48}{door} \quad
    \clsbox{145,30,180}{ceiling lamp} \quad
    \clsbox{70,240,240}{trash can} \quad
    \clsbox{240,50,230}{window} \quad
    \clsbox{210,245,60}{box} \quad
    \clsbox{250,190,212}{kitchen counter} \quad
    \clsbox{0,128,128}{cabinet} \quad
    \clsbox{220,190,255}{whiteboard} \quad
    \clsbox{170,110,40}{printer} \quad
    \clsbox{128,0,0}{computer tower} \quad
    \clsbox{170,255,195}{board} \quad
    \clsbox{128,128,0}{office chair} \quad
    \clsbox{255,215,180}{monitor} \quad
    \clsbox{0,0,128}{suitcase} \quad
    \clsbox{255,250,200}{sink} \quad
    \clsbox{70,70,70}{other classes} \quad \clsbox{220,50,32}{wrong} \quad \clsbox{190,190,190}{correct}}
   \caption{\textbf{Open-vocabulary segmentation of a ScanNet++ scene.} Both
  methods train on ScanNet and have not seen ScanNet++. The top row shows the
  scene and the prediction of Mosaic3D~\citep{lee2025mosaic3d}, and the bottom
  row shows the ground truth and the prediction of \method. The label panels
  color each point by its class, and the error panels mark wrong points in red
  and correct points in gray. Both methods choose among the 97 foreground
  classes of the benchmark. The ceiling is removed for visibility, and points
  that the benchmark ignores (wall, floor, unannotated) are light gray.}
  \label{fig:qualitative_scannetpp}
  \vspace{-0.1in}
\end{figure*}

\Cref{fig:qualitative_scannetpp} shows a ScanNet++ scene. \method
transfers to the new dataset without retraining and segments the frequent
classes well, with 91\% of the chairs, 90\% of the tables and 95\% of the
refrigerator labeled correctly. The remaining errors concentrate on classes
that the ScanNet training descriptions rarely contain, such as ceiling lamps.
For these classes the presence prediction is less reliable, and \method
assigns their points to another class, which accounts for most of the
difference to Mosaic3D on this dataset in \Cref{tab:ovs_3d}. \method
also tends to use the class names of its training data, for example
``cabinet'' for a kitchen cabinet and ``board'' for a whiteboard. Both effects
stem from the limited training data, so training on descriptions with a broader
vocabulary is a direct way to reduce them.

\input{sec_arxiv/qualitative_3d_text_queries}
\subsection{Image Queries in 3D Scenes}
\label{app:qualitative_image_query}

In this setting, the query is a photo and \method predicts which part of a 3D
scene the photo shows. Figure~\ref{fig:qualitative_image_query} shows three
frames of a ScanNet scene as queries. A close-up of the counter gives a small
region at the counter, a wider shot of the same corner gives a larger region,
and a photo of the toilet moves the region to the other end of the room.
Figure~\ref{fig:qualitative_image_query_absent} shows two photos from other
scenes. \method predicts a presence of 0.00 for the office and 0.08 for the
other bathroom, and the soft segmentation is empty in both cases. The overlap
alone is not empty. For the photo of another bathroom, it responds to the
sink of the scene, since the photo shows similar sinks. The presence removes
this response, which is why \method predicts presence separately from the
overlap.
\input{sec_arxiv/qualitative_3d_image_query}
\input{sec_arxiv/qualitative_3d_image_query_absent}

\end{document}